\documentclass[10pt,twocolumn,letterpaper]{article}

\usepackage[pagenumbers]{cvpr} 

\usepackage{cuted} 

\usepackage{currfile} 

\usepackage{caption} 
\definecolor{cvprblue}{rgb}{0.21,0.49,0.74}
\usepackage[pagebackref,breaklinks,colorlinks,allcolors=cvprblue]{hyperref}

\usepackage{fancyhdr}

\fancypagestyle{plain}{}
\fancypagestyle{empty}{}

\usepackage{booktabs}
\usepackage{multirow}
\usepackage{makecell}
\usepackage{graphicx}
\usepackage{adjustbox}
\usepackage{tabularx}

\usepackage{cuted}
\usepackage{tcolorbox}
\tcbuselibrary{skins,breakable}
\usepackage{enumitem}
\usepackage{listings}
\usepackage{needspace}
\usepackage{fvextra}

\newsavebox{\DepthThreeLeft}
\newsavebox{\DepthThreeRight}
\newsavebox{\DepthThreeAnswerRow}
\newlength{\DepthThreeTraceWidth}
\newlength{\DepthThreeTraceHeight}

\newcommand{\DepthThreeTrajectory}{%
\begingroup
\definecolor{DepthThreeInk}{HTML}{202A32}%
\definecolor{DepthThreePanel}{HTML}{F1F4F6}%
\definecolor{DepthThreeRule}{HTML}{D0D9DE}%
\definecolor{DepthThreeHeader}{HTML}{595959}%
\definecolor{DepthThreeFrame}{HTML}{999999}%
\definecolor{DepthThreeGreen}{HTML}{226957}%
\definecolor{DepthThreeRed}{HTML}{A4382C}%
\setlength{\parindent}{0pt}%
\setlength{\parskip}{0pt}%
\color{DepthThreeInk}\fontsize{9pt}{11.05pt}\selectfont
\raggedright

\newcommand{\DepthThreeQuestion}[3]{%
  \begin{minipage}[t]{0.32\linewidth}
  \vspace{0pt}\centering
  \textbf{##1}\par\vspace{3pt}%
  \begin{minipage}[c][87pt][c]{\linewidth}
    \centering ##2%
  \end{minipage}\par\vspace{3pt}%
  \begin{minipage}[t][39pt][t]{\linewidth}
    \raggedright ##3%
  \end{minipage}%
  \end{minipage}%
}%

\noindent
\DepthThreeQuestion{Block A}{%
  \includegraphics[width=\linewidth,height=87pt,keepaspectratio]{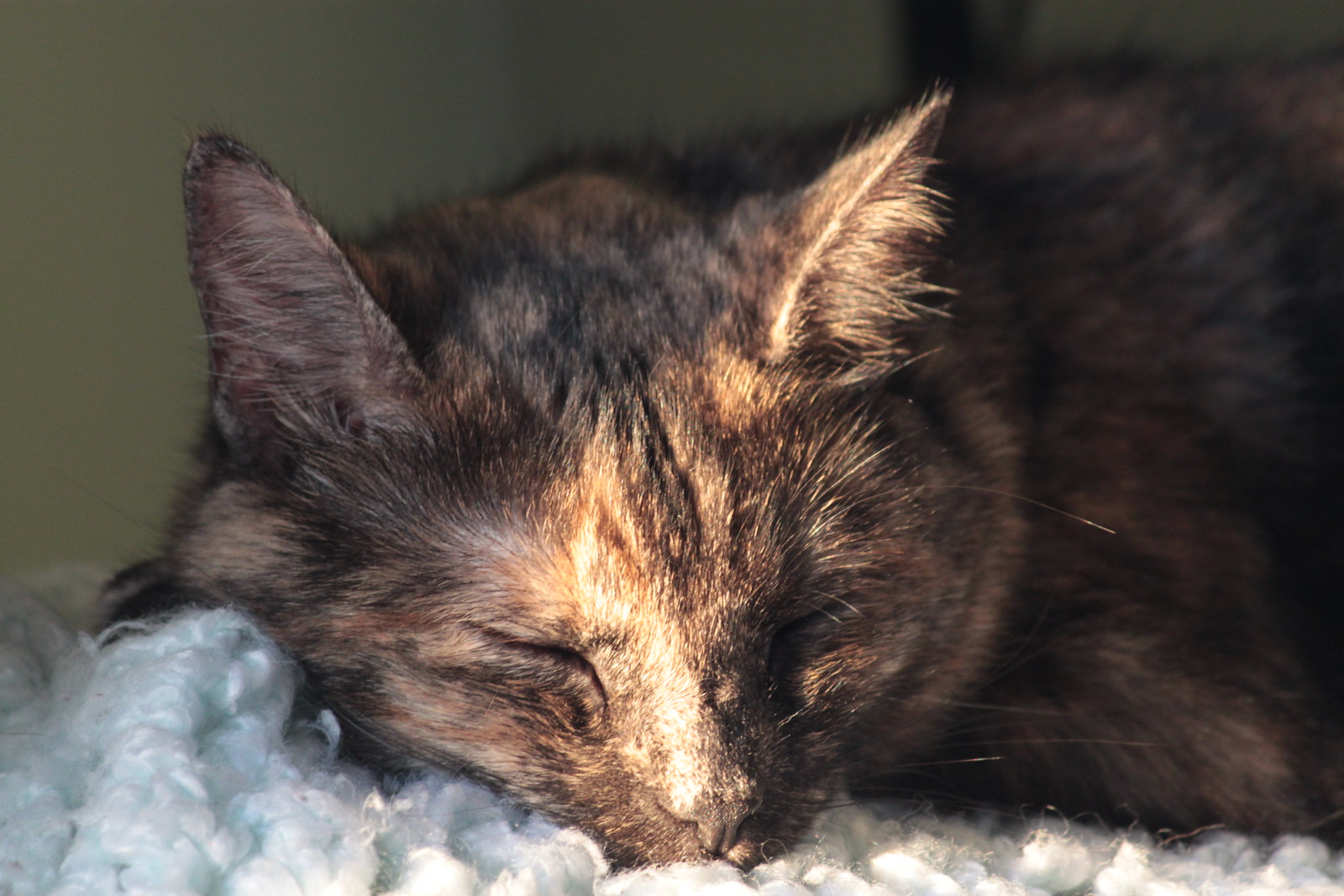}%
}{%
  How many cats are in the image? Let \(y_1\) be the number of visible cats.%
}%
\hfill
\DepthThreeQuestion{Block B}{%
  \includegraphics[width=\linewidth,height=87pt,keepaspectratio]{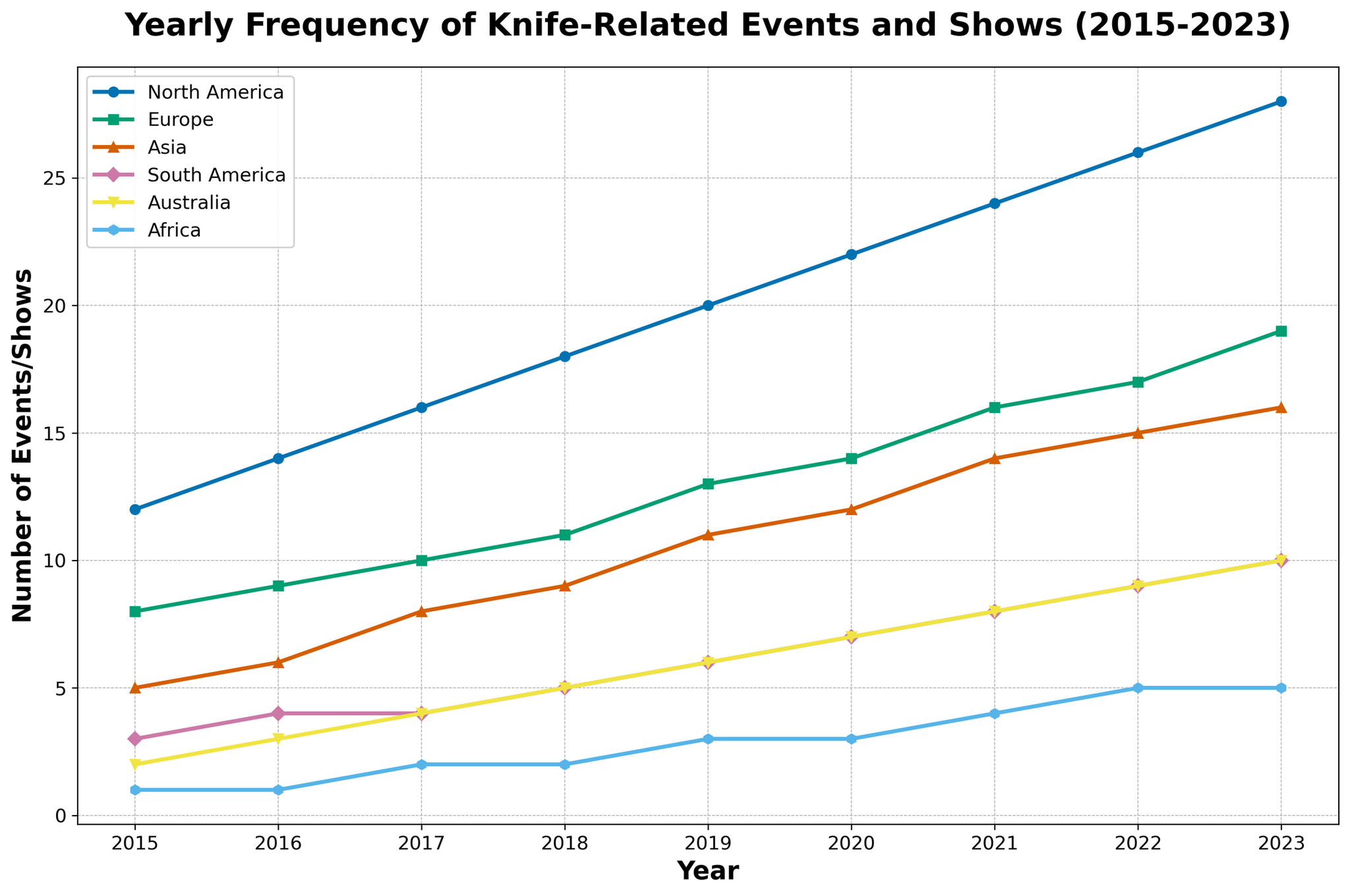}%
}{%
  How many events were held in Asia and Australia combined in year \(\tilde c_1\)?
  Let \(y_2\) be the combined count.%
}%
\hfill
\DepthThreeQuestion{Block C}{%
  \includegraphics[width=\linewidth,height=87pt,keepaspectratio]{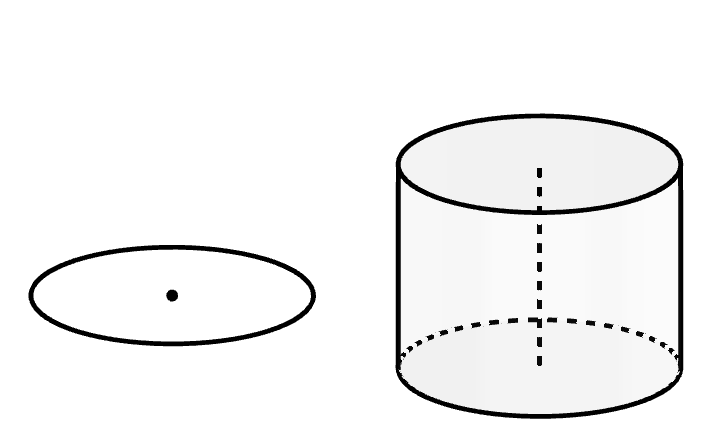}%
}{%
  The cylinder's base has area \(\pi\). If its height is \(\tilde c_2\), what is the
  ratio of its surface area to its volume?%
}%
\par

\vspace{1.5pt}%
\noindent\colorbox{DepthThreePanel}{%
  \makebox[\dimexpr\linewidth/2-\fboxsep\relax]{%
    \textbf{\(A\to B\)}\quad \(\tilde c_1=y_1+2020\)}%
  \makebox[\dimexpr\linewidth/2-\fboxsep\relax]{%
    \textbf{\(B\to C\)}\quad \(\tilde c_2=y_2-21\)}%
}\par\vspace{8pt}%

\tcbset{depth three trace/.style={
  colback=white,colframe=DepthThreeFrame,colbacktitle=DepthThreeHeader,
  coltitle=white,fonttitle=\normalfont\fontsize{10pt}{11.5pt}\selectfont\bfseries,
  boxrule=0.5pt,titlerule=0pt,arc=1mm,boxsep=0pt,
  left=7pt,right=7pt,top=6pt,bottom=5pt,toptitle=3pt,bottomtitle=3pt,
  before skip=0pt,after skip=0pt,
  fontupper=\fontsize{9pt}{11.2pt}\selectfont\raggedright,
}}%
\newcommand{\DepthThreeAnswer}[3]{%
  \noindent\textcolor{DepthThreeRule}{\rule{\linewidth}{0.45pt}}\par
  \noindent\textbf{Final answer}\quad
  \(\vphantom{\boxed{2.4}}\boxed{##1}\)\hfill\textcolor{##2}{\textbf{##3}}\par
}%

\setlength{\DepthThreeTraceWidth}{\dimexpr(\linewidth-8pt)/2\relax}%
\begin{lrbox}{\DepthThreeLeft}
\begin{minipage}[t]{\dimexpr\DepthThreeTraceWidth-15pt\relax}
\fontsize{9pt}{11.2pt}\selectfont\raggedright
\setlength{\parskip}{4pt}\setlength{\parindent}{0pt}%
\setlength{\abovedisplayskip}{3pt}\setlength{\belowdisplayskip}{3pt}%
\setlength{\abovedisplayshortskip}{2.5pt}\setlength{\belowdisplayshortskip}{3pt}%
\strut\textcolor{DepthThreeGreen}{\textbf{First, solve Block A:}} Count the number of
cats in the image. There is one cat clearly visible in the image, so \(y_1=1\).

Next, use the bridge constraint: \(\tilde c_1=y_1+2020\). Substituting the value of
\(y_1\):
\[
  \tilde c_1=1+2020=\textcolor{DepthThreeGreen}{\mathbf{2021}}.
\]

\textcolor{DepthThreeGreen}{\textbf{Now, solve Block B:}} Find the combined
number of events in Asia and Australia in the year \(\tilde c_1=2021\).
From the chart, for the year 2021, the number of events in Asia is 14, and for
Australia, it is 8. So, the combined number is \(14+8=22\).

Now, use the bridge constraint: \(\tilde c_2=y_2+(-21)\).
Since \(y_2\) is 22, we have
\[
  \tilde c_2=22-21=\textcolor{DepthThreeGreen}{\mathbf{1}}.
\]

\textcolor{DepthThreeGreen}{\textbf{Now, solve Block C:}} The height of the
cylinder is \(\tilde c_2=1 \), and its base area is \(\pi\).
The surface area of a cylinder is given by the formula \(2\pi r^2+2\pi rh\),
and the volume is \(\pi r^2h\). Here, the base area is \(\pi\), so \(r^2=1\).
So the surface area is \(2\pi(1)+2\pi(1)(1)=4\pi\).
The volume is \(\pi(1)(1)=\pi\). The ratio of surface area to volume is
\(4\pi/\pi=4\).
\end{minipage}
\end{lrbox}%

\begin{lrbox}{\DepthThreeRight}
\begin{minipage}[t]{\dimexpr\DepthThreeTraceWidth-15pt\relax}
\fontsize{9pt}{11.2pt}\selectfont\raggedright
\setlength{\parskip}{4pt}\setlength{\parindent}{0pt}%
\setlength{\abovedisplayskip}{3pt}\setlength{\belowdisplayskip}{3pt}%
\setlength{\abovedisplayshortskip}{2.5pt}\setlength{\belowdisplayshortskip}{3pt}%
\strut\textbf{Block A:} The image shows a single cat sleeping on a fluffy blanket.
Counting the number of cats visible in the image, there is one cat. So, \(y_1=1\).

\textbf{Block B:} The question asks for the combined number of events in Asia
and Australia for the year \textcolor{DepthThreeRed}{\textbf{2023}}.
According to the chart, the number of events in Asia in 2023 is 16, and the
number of events in Australia in 2023 is 10. So,
\(y_2=16+10=\textcolor{DepthThreeRed}{\mathbf{26}}\).

\textcolor{DepthThreeRed}{Now, using the bridge constraint for Block B}: \(\tilde c_1=y_1+(2020)\).
Substituting \(y_1=1\), we get
\[
  \tilde c_1=1+2020=\mathbf{2021}.
\]
This is the value for \(\tilde c_1\).

The height of the cylinder is given by \(\tilde c_2\).
From the bridge constraint, \(\tilde c_2=y_2+(-21)\).
Substituting \(y_2=26\), we get
\[
  \tilde c_2=26-21=\textcolor{DepthThreeRed}{\mathbf{5}}.
\]
So the height of the cylinder is 5.

The base area of the cylinder is \(\pi\).
The surface area of a cylinder is given by \(2\pi r^2+2\pi rh\), and the
volume is \(\pi r^2h\). Here, the base area is \(\pi\), so \(r^2=1\).
The height \(h\) is 5. The surface area is
\(2\pi(1)+2\pi(1)(5)=2\pi+10\pi=12\pi\).
The volume is \(\pi(1)(5)=5\pi\). The ratio of surface area to volume is
\(12\pi/5\pi=12/5=2.4\).
\par\emph{The ratio of the surface area to the volume of the cylinder is 2.4.}
\end{minipage}
\end{lrbox}%

\setlength{\DepthThreeTraceHeight}{\dimexpr\ht\DepthThreeRight+\dp\DepthThreeRight\relax}%
\ifdim\dimexpr\ht\DepthThreeLeft+\dp\DepthThreeLeft\relax>\DepthThreeTraceHeight
  \setlength{\DepthThreeTraceHeight}{\dimexpr\ht\DepthThreeLeft+\dp\DepthThreeLeft\relax}%
\fi
\setlength{\DepthThreeTraceHeight}{\dimexpr\DepthThreeTraceHeight+8pt\relax}%
\newcommand{\DepthThreeColumn}[5]{%
  \begin{minipage}[t]{\DepthThreeTraceWidth}
    \vspace{0pt}%
    \begin{tcolorbox}[depth three trace,title={\strut ##1}]
      \begin{lrbox}{\DepthThreeAnswerRow}
        \begin{minipage}{\linewidth}
          \DepthThreeAnswer{##3}{##4}{##5}
        \end{minipage}
      \end{lrbox}%
      \noindent\vbox{%
        \offinterlineskip
        \vbox to \DepthThreeTraceHeight{\hbox{\usebox{##2}}\vfil}%
        \hbox{\usebox{\DepthThreeAnswerRow}}%
      }\par
    \end{tcolorbox}%
  \end{minipage}%
}%
\noindent
\DepthThreeColumn{ComposeRL}{\DepthThreeLeft}{4}{DepthThreeGreen}{Correct}%
\hfill
\DepthThreeColumn{Flat-RL}{\DepthThreeRight}{2.4}{DepthThreeRed}{Incorrect}%
\par
\endgroup
}

\makeatletter
\@ifundefined{captionof}{\RequirePackage{capt-of}}{}
\makeatother

\newtcolorbox{trainingpromptbox}{
  enhanced jigsaw,
  breakable,
  height fixed for=first and middle,
  width=\linewidth,
  title={System Prompt},
  title after break={System Prompt (continued)},
  colback=white,
  colframe=black!65,
  colbacktitle=black!65,
  coltitle=white,
  fonttitle=\normalsize\bfseries,
  fontupper=\normalfont\small,
  boxrule=0.5pt,
  arc=1.5mm,
  boxsep=0pt,
  left=1em,
  right=1em,
  top=0.6em,
  bottom=0.6em,
  toptitle=0.35em,
  bottomtitle=0.35em,
  before skip=0.4\baselineskip,
  after skip=0.4\baselineskip,
  before upper={
    \setlength{\parindent}{0pt}
    \setlength{\parskip}{0.35em}
  }
}

\newlist{promptitems}{itemize}{2}
\setlist[promptitems,1]{
  label=\textbullet,
  leftmargin=1.4em,
  itemsep=0.2em,
  topsep=0.25em,
  parsep=0pt,
  partopsep=0pt
}
\setlist[promptitems,2]{
  label=\textendash,
  leftmargin=1.4em,
  itemsep=0.15em,
  topsep=0.15em,
  parsep=0pt,
  partopsep=0pt
}

\newlist{promptsteps}{enumerate}{1}
\setlist[promptsteps]{
  label=\arabic*.,
  leftmargin=1.6em,
  itemsep=0.2em,
  topsep=0.25em,
  parsep=0pt,
  partopsep=0pt
}

\newcommand{\PromptHeading}[1]{%
  \par\medskip
  {\color{black!25}\hrule height 0.3pt}%
  \smallskip
  \noindent\textbf{#1}\par\nobreak\smallskip
}

\lstdefinestyle{trainingpromptcode}{
  language={},
  basicstyle=\small\ttfamily,
  columns=fullflexible,
  keepspaces=true,
  breaklines=true,
  breakatwhitespace=false,
  breakindent=1em,
  showstringspaces=false,
  numbers=none,
  frame=none,
  upquote=true,
  mathescape=false,
  texcl=false,
  aboveskip=0.3\baselineskip,
  belowskip=0pt
}

\def\confName{CVPR}
\def\confYear{2027}

\title{Learning to Compose Visual Capabilities through Reinforcement Learning
}

\author{%
\setcounter{footnote}{1}%
Xuan-Zheng Lin$^{1,2}$ \quad
An Li$^{1,2}$ \quad
Bo Ye$^{1,2,3}$ \quad
Jian Zhao$^{3,4}$\\
Min-Ling Zhang$^{1,2}$ \quad
Tong Wei$^{1,2}$\thanks{Corresponding author.}\\[0.6em]
\textsuperscript{1}School of Computer Science and Engineering,
Southeast University, Nanjing 210096, China\\
\textsuperscript{2}Key Laboratory of Computer Network and
Information Integration (Southeast University)\\
\textsuperscript{3}Zhongguancun Academy\\
\textsuperscript{4}Zhongguancun Institute of Artificial Intelligence\\[0.3em]
}

\begin{document}
\maketitle
\begin{abstract}
Multimodal large language models (MLLMs) have shown impressive performance on individual visual tasks but struggle to generalize when reasoning requires combining heterogeneous capabilities. In this paper, we investigate whether reinforcement learning with verifiable rewards can improve compositional generalization by training MLLMs on visual task sequences in which later subtasks depend on earlier answers. We introduce ComposeVQA, a data curation method that links heterogeneous visual tasks by mapping each intermediate answer to a numerical parameter required by the next subtask. Ground-truth answers for every subtask make both intermediate and final predictions verifiable.  Building upon ComposeVQA, we further propose ComposeRL, which verifies intermediate predictions against these answers and combines the resulting auxiliary rewards with final-answer rewards. The auxiliary rewards provide partial credit for correct intermediate answers even when the final prediction is wrong, without requiring additional reward annotations. Experiments show that ComposeRL achieves stronger compositional generalization on depth-3 and depth-4 tasks and better out-of-distribution performance than conventional multitask training baselines. The dataset and  implementation code will be available upon acceptance.

\end{abstract}    
\section{Introduction}
\label{sec:intro}

\begin{figure}[!t]
    \centering
    \includegraphics[width=\linewidth]{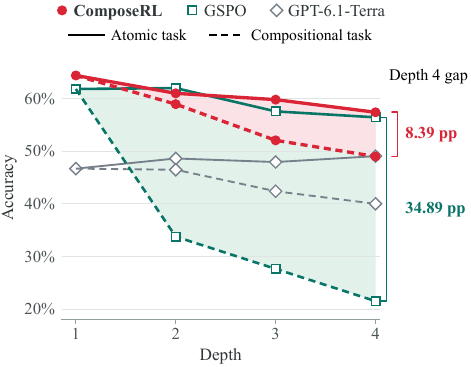}
    \caption{\textbf{The compositional accuracy gap on ComposeVQA.}
We evaluate GPT-6.1-Terra and Qwen3-VL-4B (trained with either the GSPO baseline or ComposeRL) on compositional queries of varying depths and on their constituent atomic questions.}
    \label{fig:intro}
\end{figure}

Recent advances in multimodal large language models (MLLMs), driven by large-scale pretraining and reinforcement learning with verifiable rewards (RLVR)~\cite{guo2025deepseek,yu2025dapo}, have led to strong performance on \textit{atomic} visual reasoning tasks~\cite{radford2021learning,openai2024gpt4technicalreport}.
However, real-world visual reasoning often requires models to coordinate multiple capabilities within a single reasoning trajectory.
Multitask training with RLVR improves performance on individual tasks~\cite{sarch2026vero}, but these gains do not reliably translate to \textit{compositional} visual reasoning.
As shown in \cref{fig:intro}, models that perform well on individual atomic questions exhibit substantially lower accuracy when those same questions are combined into compositional queries. Here, the compositional \textit{depth} denotes the number of sequentially dependent atomic subtasks in a reasoning chain.
This gap highlights a compositional generalization bottleneck: mastering atomic visual capabilities does not guarantee that a model can combine them while respecting dependencies between subtasks.

Prior benchmarks for compositional visual reasoning have primarily focused on combining elementary visual operations and generalizing to held-out compositions~\cite{hudson2019gqa,bogin2021covr}, while \citet{shen2026mm-condchain} extend evaluation to multi-step chains of visually grounded conditions.
Beyond evaluation, \citet{wu2026visual} use supervised instruction tuning on examples that require multiple visual capabilities.
However, supervised imitation may struggle to generalize to reasoning trajectories that differ from those represented in the training data.
Related RL-based approaches encourage self-questioning~\cite{amjith2026selfquestioning}, reward progress on intermediate visual subgoals~\cite{li2025unveiling} and reasoning factors~\cite{gu2026cogs} within single-image tasks, without directly targeting explicit dependencies across heterogeneous visual capabilities~\cite{yue2024mmmupro,masry2022chartqa,paiss2023countbench}.
Meanwhile, recent studies in symbolic reasoning show that RL on composed tasks can enable generalization to longer reasoning chains~\cite{yuan2026from,he2026compositional}.

This paper aims to answer the following question in multimodal reasoning: \textit{Can RL training on chains of interdependent visual questions improve a model's ability to compose diverse visual capabilities?}
Investigating this question requires addressing three challenges:
(i) \textit{Task dependencies}: simply concatenating visual questions allows independent solutions or shortcuts that bypass intermediate reasoning, so each downstream question must be instantiated using an upstream answer;
(ii) \textit{Data curation}: isolating the effect of compositional training requires constructing heterogeneous task chains from the same atomic questions used by the independent-task baseline; and
(iii) \textit{Reward design}: terminal answer correctness alone provides sparse feedback over multi-step trajectories~\cite{cui2026process}, while annotating intermediate reasoning steps is costly at scale~\cite{lightman2024lets}.

To address these challenges, we propose \textbf{ComposeRL}, an RL framework that trains multimodal models to compose diverse visual capabilities.
ComposeRL builds on \textbf{ComposeVQA}, which constructs compositional problems by linking heterogeneous atomic visual tasks through explicit answer dependencies.
Rather than naively concatenating questions, ComposeVQA employs a numerical bridging mechanism that maps each upstream answer to a parameter required by the next subtask.
This structure encourages models to interpret visual evidence, propagate intermediate results, and use those results in downstream reasoning, reducing opportunities for shortcuts that bypass the intended dependencies.
During RL training, ComposeRL supplements final-answer rewards with intermediate rewards obtained by verifying subtask predictions against their existing ground-truth answers.
This provides feedback on intermediate answers without requiring additional manual annotations.
Interestingly, we show that models trained only on depth-2 compositions generalize to deeper reasoning chains and improve out-of-distribution performance.

In summary, our contributions are:
\begin{itemize}[leftmargin=*]
    \item We introduce ComposeVQA, a flexible data construction method that links heterogeneous atomic visual tasks through numerical bridges, making downstream questions depend explicitly on upstream answers. This design discourages independent subtask solving and preserves ground-truth intermediate answers without additional manual annotation.
    \item We propose ComposeRL, a multimodal RL method that trains models to compose visual capabilities across dependent subtasks. It combines terminal rewards with intermediate rewards obtained by verifying subtask predictions against the ground-truth retained by ComposeVQA.
    \item We show that ComposeRL outperforms standard multitask RL baselines on compositional visual reasoning by up to 25.67\% while maintaining performance on atomic tasks. With RL training restricted to depth-2 compositions, models achieve better generalization to depth-3 and depth-4 tasks, and improve performance on multimodal out-of-distribution benchmarks.
\end{itemize}
\section{Related Work}
\label{sec:related work}

\noindent
\textbf{Reinforcement Learning for Visual Reasoning.}
Reinforcement learning with verifiable rewards~\cite{openaio1,guo2025deepseek} has gained widespread attention across visual domains, progressing from atomic perception tasks encompassing classification, grounding, and counting~\cite{liu2025visual,shen2025vlm,yu2025perceptionr1} to complex, multi-step reasoning. To tackle complex reasoning trajectories, recent works have either bootstrapped RL from supervised reasoning traces~\cite{huang2026visionr1,tan2025reasonrft,deng2025openvlthinker} or optimized sample efficiency through online filtering and reward-variance replay~\cite{meng2026mmeureka,wang2025vlrethinker}. Meanwhile, existing multitask frameworks support these diverse objectives by using multiple reward signals~\cite{coreteam2025mimovltechnicalreport,bai2025qwen3vltechnicalreport} and routing examples to task-specific verifiers~\cite{sarch2026vero}. However, these approaches treat heterogeneous capabilities as disjoint samples pooled within the same batch. 
In this paper, we contrast RL on a mixture of multitask visual questions against RL on compositional tasks assembled from the same questions. 

\begin{figure*}[!ht]
    \centering
    \includegraphics[width=\textwidth]{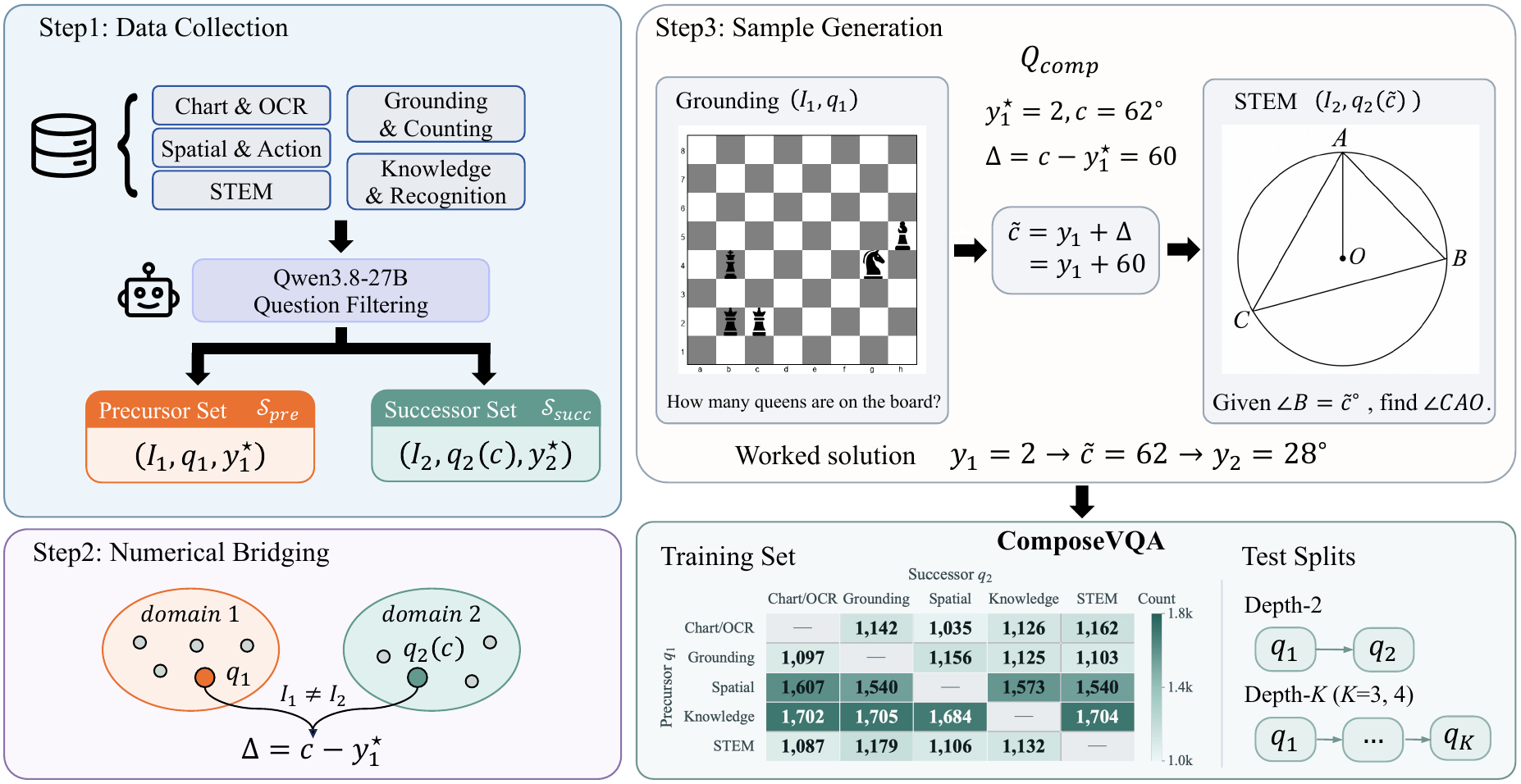}
    \caption{\textbf{Our proposed ComposeVQA data curation pipeline.} We filter atomic visual questions from Vero into precursor and successor sets, then pair tasks from different capability domains, each with a distinct input image. The bottom right panel shows training sample counts by ordered precursor--successor domain pair, alongside the test splits at depths 2, 3, and 4.}
    \label{fig:pipeline}
\end{figure*}

\noindent
\textbf{Compositional Reasoning and Generalization.}
Compositional generalization concerns whether models can solve problems by combining familiar components in ways unseen during training. Early benchmarks held out novel combinations of simple commands~\cite{lake2018generalization,keysers2020measuring,hupkes2020compositionality}, and recent evaluations probe more complex tasks, such as combining diverse writing skills~\cite{yu2024skillmix}, mathematical techniques~\cite{sun2025omegallmsreasonoutside}, and multi-step algorithmic operations~\cite{dziri2023faith}. Beyond evaluation, existing works reveal that exposing models to multi-skill demonstrations enhances transfer to more complex compositions~\cite{zhao2024can, xiao2026fromatob}. \citet{yuan2026from} compare RL on individual string transformations with RL on their compositions and show that training on two-function compositions generalizes to deeper compositions. In the visual domain, MMComposition~\cite{hua2024mmcomposition} probes compositional perception and reasoning, and MM-CondChain~\cite{shen2026mm-condchain} evaluates reasoning over chains of programmatically verified visual conditions. Additionally, \citet{li2025unveiling} introduce RL-Ground, which prompts models to describe the image before reasoning to improve compositional reasoning. In contrast, ComposeVQA links existing VQA questions across domains and images by mapping each preceding answer to a parameter in the next question. ComposeRL reuses the VQA labels to verify and reward both intermediate and final answers.



\section{Methodology}
\label{sec:methodology}
\subsection{A New Data Curation Approach for VQA}
\label{sec:dataset_construction}

This paper first presents a new data curation framework (see \cref{fig:pipeline}) for constructing compositional visual tasks with strict dependencies between subtasks. This framework enables us to investigate whether compositional tasks encourage models to integrate distinct capabilities during RL training. Each instance combines atomic tasks from different visual reasoning categories, requiring the model to coordinate multiple capabilities within a single trajectory. The subtasks are linked sequentially: the output of a precursor subtask directly parameterizes a key condition of its successor, reducing opportunities for non-compositional visual shortcuts. To support fair baseline comparisons, the framework also generates an aligned flat multi-task mixture from the same atomic tasks. It further extends to chains of $K \geq 3$ atomic tasks to probe generalization to greater compositional depths.

The synthesis process consists of three stages: 1) data collection, 2) numerical bridging, and 3) compositional sample generation.

\noindent
\textbf{Data Collection.}
We source atomic instances from Vero~\cite{sarch2026vero}, spanning five representative visual reasoning domains: (i) \textit{Chart \& OCR}, (ii) \textit{STEM reasoning}, (iii) \textit{Spatial \& Action understanding}, (iv) \textit{Knowledge \& Recognition}, and (v) \textit{Grounding \& Counting}. We represent an atomic task at position $i$ in a dependency chain as $(I_i, q_i, y_i^\star)$, where $I_i$ denotes its input image, $q_i$ its query, and $y_i^\star$ its ground-truth.
To establish dependency chains, we partition qualified atomic instances filtered using Qwen3.8-27B~\cite{qwen3.8} (see Appendix \ref{appendix:question_filtering}) into a precursor task set $\mathcal{S}_{\text{pre}}$ and a successor task set $\mathcal{S}_{\text{succ}}$ based on their I/O semantics:
\begin{itemize}[leftmargin=*]
    \item \textbf{Precursor Set ($\mathcal{S}_{\text{pre}}$).} Each precursor instance $(I_1, q_1, y_1^\star)$ is required to yield an unambiguous scalar output $y_1^\star \in \mathbb{R}$. For quantitative questions, $y_1^\star$ is taken directly from the ground-truth, and for categorical or multiple-choice questions, the ground-truth option is mapped to a canonical integer index via a bijective rule.
    \item \textbf{Successor Set ($\mathcal{S}_{\text{succ}}$).} Each successor instance $(I_2, q_2(c), y_2^\star)$ inherently contains a valid numerical parameter $c \in \mathbb{R}$ within its question text $q_2(c)$ (e.g., a geometric angle, a coordinate offset, or a counting bound) whose value is strictly prerequisite for deriving the terminal ground-truth answer $y_2^\star$.
\end{itemize}
Both sets retain their source images and ground-truth labels, where the precursor answer $y_1^\star$ subsequently serves as a reference for intermediate-answer rewards.

\noindent
\textbf{Bridge \& Compose.}
We sample a precursor instance $(I_1, q_1, y_1^\star) \in \mathcal{S}_{\text{pre}}$ and a successor instance $(I_2, q_2(c), y_2^\star) \in \mathcal{S}_{\text{succ}}$ subject to the cross-capability constraint: the two tasks must be from different domains and reference distinct visual contexts.
Let $y_1$ denote the intermediate prediction for $q_1$.
To establish an explicit cross-task dependency, we calculate a sample-specific scalar offset $\Delta \in \mathbb{R}$ and define the numerical bridge as:
\begin{equation}
\label{eq:bridge_formulation}
\Delta = c - y_1^\star, \qquad \tilde{c} = y_1 + \Delta.
\end{equation}
The compositional query $Q_{\text{comp}}$ presents both sub-problems along with their corresponding visual inputs in dependency order, reformulating the successor question into $q_2(\tilde{c})$ by substituting $c$ with $\tilde{c} = y_1 + \Delta$:
\begin{equation}
Q_{\text{comp}} = \big\langle (I_1,q_1),\; \tilde c=y_1+\Delta,\; (I_2,q_2(\tilde c)) \big\rangle.
\end{equation}
Under this formulation, solving the compositional query demands that the model first resolve $y_1$ over $I_1$, evaluate the transition variable $\tilde{c}$, and project $\tilde{c}$ into $q_2$ to deduce the terminal answer $y_2$. 
Crucially, when the precursor prediction is accurate ($y_1 = y_1^\star$), the bridged condition collapses to the original configuration:
\begin{equation}
\tilde{c} = y_1^\star + (c - y_1^\star) \equiv c,
\end{equation}
thereby restoring $q_2(\tilde{c})$ back to its original condition $q_2(c)$. Consequently, the terminal ground truth $y_2^\star$ and its verification metric remain valid without additional labeling. When \(y_1 \ne y_1^\star\), the prediction error shifts the successor parameter, yielding \(\tilde{c}-c=y_1-y_1^\star\ne0\). This shift alters the condition specified in \(q_2\) and can lead to an incorrect final answer. To ensure task integrity, we further filter the composed samples via automated verification to rule out possible intermediate answer leakage and shortcut solutions that bypass $q_1$ (see Appendix \ref{app:compositional_verification}).

\begin{tcolorbox}[
  width=\linewidth,
  title={An Example},
  colback=blue!2,
  colframe=blue!25!gray,
  colbacktitle=blue!7,
  coltitle=black,
  fonttitle=\small\bfseries,
  fontupper=\small,
  boxrule=0.45pt,
  arc=1mm,
  boxsep=0.8mm,
  left=1.2mm,
  right=1.2mm,
  top=0.8mm,
  bottom=0.8mm,
  before skip=0.5\baselineskip,
  after skip=0.5\baselineskip
]
\Cref{fig:pipeline} illustrates a concrete instance bridging
\textit{Visual Counting} and \textit{STEM Reasoning}.
The precursor task presents a chessboard image $I_1$ and queries the count
of queens ($y_1^\star = 2$). The successor task provides a geometric diagram
$I_2$ with $\angle B = 62^\circ$ (hence $c = 62$) and queries $\angle CAO$.

\smallskip
Applying \cref{eq:bridge_formulation} yields $\Delta = 62 - 2 = 60$,
transforming the successor condition into $\angle B = \tilde{c}^\circ$
where $\tilde{c} = y_1 + 60$. The model must correctly count the two queens
to recover \mbox{$\angle B = 62^\circ$}, from which it deduces the final
answer $y_2 = 28^\circ$.
\end{tcolorbox}

\subsection{Compose Reinforcement Learning}
\label{sec:rl_training}

Answering compositional multimodal queries $Q_{\text{comp}}$ requires a model to coordinate multi-step reasoning, accurately ground intermediate visual evidence, and propagate correct variable values across subtasks. We optimize these capabilities via Group Sequence Policy Optimization (GSPO)~\cite{zheng2025gspo} with a new reward design that combines intermediate and terminal outcome supervision.

\noindent
\textbf{Policy Optimization.}
Given a compositional query $Q_{\text{comp}} \in \mathcal{D}_{\text{comp}}$, the model generates a reasoning trajectory $o$ that includes the intermediate reasoning path, the precursor answer $y_1$, and the terminal answer $y_2$. 
For each input $Q_{\text{comp}}$, GSPO samples a group of $G$ candidate trajectories $\{o_1, o_2, \dots, o_G\}$ from the previous policy $\pi_{\theta_{\text{old}}}$ and then optimizes the current policy $\pi_\theta$ by maximizing
\begin{equation}
\label{eq:gspo_objective}
\begin{aligned}
&\mathcal{J}_{\text{GSPO}}(\theta)
= \mathbb{E}_{\substack{
    Q_{\text{comp}} \sim \mathcal{D}_{\text{comp}} \\
    \{o_i\}_{i=1}^{G} \sim \pi_{\theta_{\text{old}}}(\cdot \vert Q_{\text{comp}})
}}
\Biggl[ \frac{1}{G}\sum_{i=1}^{G}
\Bigl(
\min\Bigl\{
    \rho_i(\theta) A_i,
\\
&\qquad
    \operatorname{clip}\bigl(
        \rho_i(\theta), 1-\varepsilon, 1+\varepsilon
    \bigr) A_i
\Bigr\} -\beta\, D_{\text{KL}}
    \bigl(\pi_\theta \parallel \pi_{\text{ref}}\bigr)
\Bigr)
\Biggr],
\end{aligned}
\end{equation}
where $\rho_i(\theta)=\exp\left(\frac{1}{|o_i|}
\sum_{t=1}^{|o_i|}\log\frac{
\pi_\theta(o_{i,t} \mid Q_{\text{comp}}, o_{i,<t})}{
\pi_{\theta_{\text{old}}}
(o_{i,t} \mid Q_{\text{comp}}, o_{i,<t})}\right)$ denotes the sequence-level importance weight of trajectory $o_i$ between the current policy $\pi_\theta$ and the sampling policy $\pi_{\theta_{\text{old}}}$. Hyper-parameters $\varepsilon$ and $\beta$ control the clipping range of importance sampling ratio and the weight of KL penalty~\cite{yu2025dapo,liu2025understanding}, respectively. 
The estimated advantage $A_i$ of each trajectory $o_i$ is computed by standardizing its scalar reward $R_i$ against the group statistics:
\begin{equation}
\label{eq:advantage}
A_i = \frac{R_i - \text{mean}\big(\{R_1, \dots, R_G\}\big)}{\text{std}\big(\{R_1, \dots, R_G\}\big) + \delta}.
\end{equation}
Here, $R_i$ is evaluated using a rule-based verifier to mitigate reward hacking~\cite{guo2025deepseek,team2025kimi} and $\delta > 0$ is a small constant ensuring numerical stability.
In our setup, we set $\beta=0$ to allow more flexible policy updates and apply a soft overlong penalty~\cite{yu2025dapo} whose magnitude increases linearly as the sequence length approaches the context limit.

\noindent
\textbf{Intermediate Supervision.}
Standard reinforcement learning paradigms for visual reasoning typically rely on sparse, outcome-only feedback evaluated strictly on the final prediction $y_2$. However, in sequential compositional tasks, terminal failure may stem from precursor errors ($y_1 \neq y_1^\star$), which perturb the successor condition ($\tilde{c} \neq c$) and compound downstream reasoning collapse. Evaluating solely on $y_2$ exacerbates the reward assignment challenge, as the policy cannot differentiate whether a failure occurred when answering $q_1$ or $q_2$.

Benefiting from our data curation (\cref{sec:dataset_construction}), the reference ground-truth $y_1^\star$ for the precursor query $q_1$ is inherently preserved and verified. We exploit this property to introduce intermediate answer supervision without requiring human annotation. 
For each sampled rollout $o_i$, we parse the intermediate prediction $y_1$ and the final prediction $y_2$, formulating the compositional scalar reward $R_i$ as:
\begin{equation}
\label{eq:total_reward}
\begin{aligned}
R_i &=
(1-\lambda_{\text{fmt}})
\Bigl[
(1-\lambda_{\text{mid}})R_{\text{term}}(y_2,y_2^\star) \\
&\quad
+\lambda_{\text{mid}}R_{\text{mid}}(y_1,y_1^\star)
\Bigr]
+\lambda_{\text{fmt}}R_{\text{fmt}}(o_i).
\end{aligned}
\end{equation}
where $\lambda_{\text{mid}} \in [0,1]$ balances the intermediate and terminal answer rewards, and $\lambda_{\text{fmt}} \in [0,1]$ controls the proportion of the total reward assigned to format compliance.

\noindent
\textbf{Reward Design.}
Following the success of verifiable rewards in RL~\cite{shao2024grpo,wang2025beyond,guo2025deepseek}, we use rule-based rewards to evaluate model output. For answer extraction, we require the model to output the intermediate prediction $y_1$ within \verb|<q1_answer></q1_answer>| and the terminal prediction $y_2$ within \verb|\boxed{}| in the training prompt (in Appendix \ref{appendix:training_prompt}). Both predictions are evaluated against their ground-truth answers using task-specific verifiers:
\begin{equation}
\label{eq:answer_verification}
\begin{aligned}
R_{\text{mid}}(y_1,y_1^\star)
&= \text{Verifier}_{q_1}(y_1,y_1^\star), \\
R_{\text{term}}(y_2,y_2^\star)
&= \text{Verifier}_{q_2}(y_2,y_2^\star),
\end{aligned}
\end{equation}
where $\text{Verifier}_{q_j}$ denotes the rule-based verifier for subtask $q_j$ designed by \citet{sarch2026vero}. For binary-scored tasks, it returns $1$ if the extracted prediction is correct under the task-specific matching or numerical-tolerance
rules, and $0$ otherwise. Tasks with graded evaluation retain their corresponding scoring functions. An extraction failure assigns zero reward to the affected answer component.

The format reward $R_{\text{fmt}}(o_i)$ evaluates compliance with the expected output structure. When the structure is invalid, both answer rewards are set to zero. Together, these components provide a training signal that rewards intermediate, terminal task correctness, and format compliance.

\begin{table*}[!ht]
\centering
\caption{\textbf{Main evaluation results on ComposeVQA.} Models are evaluated across single atomic capability tasks and cross-capability tasks under different compositional depths. For GPT-6.1-Terra, evaluations are conducted under zero-shot settings. All reported metrics are mean@1 accuracy (\%). Best results in each column are in \textbf{bold}.} 
\label{tab:main_results}
\resizebox{\textwidth}{!}{
\begin{tabular}{l | ccccc c | cccc | c}
\toprule
\multirow{3.2}{*}{\textbf{Method}} & \multicolumn{6}{c|}{\textbf{Single-Capability}} & \multicolumn{4}{c|}{\textbf{Cross-Capability}} & \textbf{Overall} \\
\cmidrule(lr){2-7} \cmidrule(lr){8-11} \cmidrule(lr){12-12}
& \textbf{\makecell{Chart \&\\OCR}} & \textbf{\makecell{Grounding \&\\Counting}} & \textbf{\makecell{Knowledge \&\\Recognition}} & \textbf{\makecell{Spatial \&\\Action}} & \textbf{STEM} & \textbf{Avg.} & \textbf{Depth-2} & \textbf{Depth-3} & \textbf{Depth-4} & \textbf{Avg.} & \textbf{Avg.} \\
\midrule
\multicolumn{11}{c}{\textit{Qwen3-VL-2B-Instruct}} \\
\midrule
Zero-shot                  & 11.11 & 6.24 & 7.17 & 4.54 & 9.53 & 7.72 & 4.61 & 0.53 & 0.07 & 1.74 & 4.73 \\
Flat-RL                    & 61.80 & \textbf{67.46} & \textbf{69.40} & 37.29 & 63.00 & 59.79 & 30.40 & 23.65 & 16.37 & 23.47 & 41.63 \\
ComposeRL w/o Inter. Sup. & 62.30 & 62.97 & 65.90 & 36.54 & 64.11 & 58.36 & 46.56 & 39.74 & 32.17 & 39.49 & 48.93 \\
ComposeRL                & \textbf{63.51} & 66.18 & 67.84 & \textbf{37.78} & \textbf{66.29} & \textbf{60.32} & \textbf{48.96} & \textbf{41.23} & \textbf{35.44} & \textbf{41.88} & \textbf{51.10} \\
\midrule
\multicolumn{11}{c}{\textit{Qwen3-VL-4B-Instruct}} \\
\midrule
Zero-shot                  & 38.55 & 46.83 & 40.22 & 13.27 & 21.10 & 31.99 & 5.12 & 1.38 & 0.67 & 2.39 & 17.19 \\
Flat-RL                    & 65.60 & \textbf{68.05} & 66.00 & \textbf{41.11} & 68.10 & 61.77 & 33.74 & 27.62 & 21.50 & 27.62 & 44.70 \\
ComposeRL w/o Inter. Sup. & 65.33 & 66.25 & 71.68 & 39.06 & 69.90 & 62.44 & 54.64 & 49.67 & 45.40 & 49.90 & 56.17 \\
ComposeRL                & \textbf{67.29} & 67.84 & \textbf{73.46} & 40.97 & \textbf{72.13} & \textbf{64.34} & \textbf{58.89} & \textbf{52.02} & \textbf{48.96} & \textbf{53.29} & \textbf{58.82} \\
\midrule
GPT-6.1-Terra              & 58.60 & 35.90 & 52.20 & 48.87 & 37.70 & 46.65 & 46.44 & 42.36 & 39.97 & 42.92 & 44.79 \\
\bottomrule
\end{tabular}
}
\end{table*}

\section{Experiments}
\label{sec:experiments}
\subsection{Experimental Setting}

\noindent
\textbf{Training Setup.}
\label{sec:training_setup}
We conduct experiments across two multimodal foundation models: \texttt{Qwen3-VL-2B-Instruct} and \texttt{Qwen3-VL-4B-Instruct}~\cite{bai2025qwen3vltechnicalreport}. Policy optimization is performed via GSPO~\cite{zheng2025gspo} with a group size $G = 8$ and an importance sampling clipping threshold $\varepsilon = 3 \times 10^{-4}$. We adopt an initial learning rate of $1 \times 10^{-6}$ scheduled with a cosine decay and 40 warm-up steps, alongside gradient norm clipping set to 1.0. We enable intermediate supervision after the warm-up to mitigate early advantage spikes.
The global batch size is configured to 256. Rollouts are sampled with temperature 1.0, top-$p = 1.0$, and a maximum context completion budget of 8,192 tokens. Following the reward balancing convention in~\citet{sarch2026vero}, we set the format reward weight $\lambda_{\text{fmt}} = 0.2$ and intermediate answer supervision weight $\lambda_{\text{mid}} = 0.25$ in \cref{eq:total_reward}. We train \texttt{Qwen3-VL-2B-Instruct} for 352 steps and the larger \texttt{Qwen3-VL-4B-Instruct} for 176 steps. For the 2B model, we train on $8 \times \text{NVIDIA A800-80GB}$ GPUs, while the 4B model is trained on $8 \times \text{NVIDIA H100}$ GPUs.

\noindent
\textbf{Evaluation Benchmarks.}
We evaluate ComposeRL models across two primary dimensions. \textbf{(i) Compositional Depth Generalization}: To examine whether explicit dependency training facilitates compositional reasoning and generalizes to deeper reasoning horizons, we construct three dedicated evaluation splits in ComposeVQA (see \cref{fig:pipeline}): a depth-2 compositional split covering all pairwise permutations across the 5 atomic capability domains ($N=5000$), a depth-3 split chaining three heterogeneous atomic subtasks ($N=5000$), and a depth-4 split extending the chain to four subtasks ($N=3000$). We report the accuracy on the terminal answer. 
\textbf{(ii) Out-of-Domain (OOD) Generalization}: To verify that compositional optimization enhances fundamental domain capabilities, we benchmark models across four distinct visual reasoning categories: (a) \textit{STEM Reasoning}: MMMU-Pro~\cite{yue2024mmmupro} (4-option, 10-option, and Vision-only splits), MathVista~\cite{lu2024mathvista}, MathVision~\cite{wang2024mathvision}, and MathVerse~\cite{zhang2024mathverse}; (b) \textit{General VQA}: RealWorldQA~\cite{realworldqa} and MMStar~\cite{chen2024mmsatr}; (c) \textit{Chart \& Document Understanding}: DocVQA~\cite{mathew2021docvqa}, ChartQAPro~\cite{masry2022chartqa}, and Charxiv (RQ split)~\cite{wang2024charxiv}; and (d) \textit{Visual Grounding \& Counting}: CountBenchQA~\cite{paiss2023countbench}.

For inference across all evaluation benchmarks, we draw one rollout per sample using temperature 0.6, top-$p = 1.0$, and an expanded output up to 16,384 tokens to accommodate deep reasoning paths, reporting mean@1 accuracy.

\noindent
\textbf{Baselines.}
We compare against four representative baselines: (i) \textbf{Zero-shot}: the initial instruction-tuned checkpoint evaluated directly without reinforcement learning; (ii) \textbf{Flat-RL}: model trained on the identical set of atomic tasks presented independently without cross-capability dependencies for the same training steps; (iii) \textbf{ComposeRL w/o Intermediate Supervision}: our compositional training optimized solely with terminal feedback (set $\lambda_{\text{mid}} = 0$); and (iv) Frontier model \textbf{GPT-6.1-Terra}, providing an external calibration of current state-of-the-art multimodal reasoning on compositional tasks.

\subsection{Main Results}
\label{sec:main_result}

\noindent
\textbf{Compositional Depth Generalization.}
\cref{tab:main_results} evaluates model performance as reasoning depth increases from single-capability tasks to cross-capability compositional tasks. Under the zero-shot setting, base models exhibit a severe performance collapse as composition depth increases: while scaling model size from 2B to 4B improves single-capability accuracy (from 7.72\% to 31.99\%), accuracy on depth-2 queries remains below 6\% and drops to near zero beyond depth-2. Flat-RL masters individual capability tasks but fails to resolve compositional ones, losing roughly half of its single-task accuracy on depth-2 queries and degrading further on longer chains. In contrast, ComposeRL markedly narrows this compositional gap across both model scales, achieving 48.96\% (+18.56\% over Flat-RL) for the 2B model and 58.89\% (+25.15\% over Flat-RL) for the 4B model on depth-2 tasks, respectively. Although trained exclusively on depth-2 tasks, ComposeRL generalizes directly to unseen depth-3 and depth-4 tasks: the 4B model achieves 52.02\% on depth-3 and 48.96\% on depth-4, outperforming zero-shot \texttt{GPT-6.1-Terra}. Similarly, the 2B model reaches 41.23\% on depth-3 and 35.44\% on depth-4, nearly doubling Flat-RL.

\begin{figure*}[!ht]
    \centering
    \includegraphics[width=\textwidth]{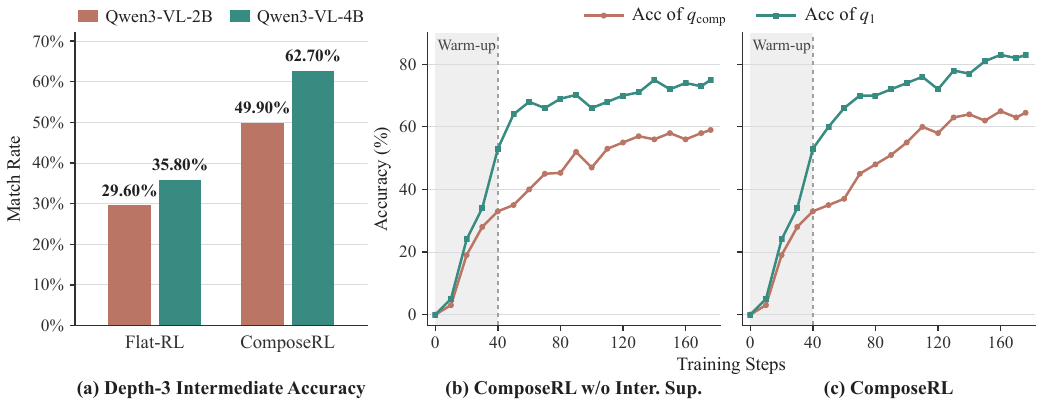}
    \caption{\textbf{(a)} Intermediate answer match rates for Flat-RL and ComposeRL across Depth-3 test rollouts, where both intermediate predictions must match ground-truth. \textbf{(b) \& (c)} Training accuracy on $q_1$ and $q_{\mathrm{comp}}$ without and with intermediate process supervision on \texttt{Qwen3-VL-4B}, respectively. Gray shading marks the shared 40-step warm-up.}
    \label{fig:analysis}
\end{figure*}

\noindent
\textbf{Impact of Intermediate Supervision.}
Incorporating intermediate answer supervision consistently elevates performance across all compositional depths and model scales over outcome-only ComposeRL training, raising overall accuracy to 51.10\% on the 2B model (+2.17\%) and 58.82\% on the 4B model (+2.65\%). Notably, these gains amplify with model capacity, boosting the accuracy of the 4B model by +4.25\% on depth-2 tasks, +2.35\% on depth-3 tasks and +3.56\% on depth-4 tasks. We attribute this improvement to mitigating reward assignment ambiguity along sequential trajectories. Under outcome-only rewards, any downstream error penalizes the entire rollout even when the precursor subtask is solved correctly. By assigning partial reward to verified intermediate answers, ComposeRL protects valid precursor reasoning and stabilizes variable propagation across deeper reasoning, which is further supported by the higher intermediate match rates in \cref{fig:analysis} (a).


\noindent
\textbf{Preservation of Atomic Capabilities.}
A natural question is whether optimizing for cross-capability composition compromises proficiency on atomic tasks. As shown in the left columns of \cref{tab:main_results}, ComposeRL preserves atomic performance and achieves the highest average single-capability accuracy across both scales (60.32\% on the 2B model and 64.34\% on the 4B model). Rather than creating a trade-off between atomic performance and compositional reasoning, compositional training yields positive transfer to tasks that inherently require multi-step reasoning. Specifically, ComposeRL outperforms Flat-RL on domains requiring symbolic and quantitative reasoning, improving Chart \& OCR by +1.71\% and +1.69\%, and STEM reasoning by +3.29\% and +4.03\% on the 2B and 4B models, respectively.

\begin{table}[htbp]
\centering
\caption{\textbf{Out-of-Domain generalization results across diverse multimodal benchmarks.} All results are reported on \texttt{Qwen3-VL-2B} variants using mean@1 accuracy (\%). Results marked with $\dagger$ are taken from~\cite{luo2026rlforgets}.}
\label{tab:ood_evaluation_2b}
\resizebox{\columnwidth}{!}{
\begin{tabular}{ll | cccc}
\toprule
\multirow{3.5}{*}{\textbf{Dimension}} & \multirow{3.5}{*}{\textbf{Benchmark}} & \multicolumn{4}{c}{\textbf{Qwen3-VL-2B}} \\
\cmidrule(lr){3-6}
& & \textbf{Base} & \textbf{Flat-RL} & \textbf{\makecell{ComposeRL\\w/o Inter. Sup.}} & \textbf{ComposeRL} \\
\midrule
\multirow{4}{*}{STEM} 
& MMMU-Pro\textsubscript{avg}   & 33.74$^{\dagger}$ & 37.92 & 39.02 & \textbf{39.98} \\
& MathVista\textsubscript{mini}         & 48.00$^{\dagger}$ & 66.60 & 68.80 & \textbf{70.40} \\
& MathVision\textsubscript{TEST}        & 14.87$^{\dagger}$ & 23.36 & 29.01 & \textbf{30.59} \\
& MathVerse\textsubscript{mini}         & 31.12$^{\dagger}$ & 36.27 & 43.60 & \textbf{45.41} \\
\midrule
\multirow{2}{*}{\makecell[l]{General\\VQA}} 
& RealWorldQA            & 57.78$^{\dagger}$ & \textbf{61.31} & 58.04 & 58.54 \\
& MMStar                 & 52.80$^{\dagger}$ & 54.87 & 60.00 & \textbf{62.20} \\
\midrule
\multirow{3}{*}{\makecell[l]{Chart / Doc\\Understanding}} 
& DocVQA\textsubscript{VAL}             & 56.50$^{\dagger}$ & \textbf{88.67} & 88.29 & 87.88 \\
& ChartQAPro            & 22.35 & 22.25 & 23.40 & \textbf{24.68} \\
& Charxiv\textsubscript{(RQ)}           & 26.70$^{\dagger}$ & 27.30 & 28.70 & \textbf{30.45} \\
\midrule
\multirow{1}{*}{Grounding} 
& CountBenchQA             & 83.30$^{\dagger}$ & 82.69 & 84.52 & \textbf{84.67} \\
\midrule
\multicolumn{2}{l|}{\textbf{Average}} & 42.72 & 50.12 & 52.34 & \textbf{53.48} \\
\bottomrule
\end{tabular}
}
\end{table}

\begin{table}[htbp]
\centering
\caption{\textbf{Out-of-Domain generalization results across diverse multimodal benchmarks.} All results are reported on \texttt{Qwen3-VL-4B} variants using mean@1 accuracy (\%). Results marked with $\dagger$ are taken from~\cite{luo2026rlforgets}.}
\label{tab:ood_evaluation_4b}
\resizebox{\columnwidth}{!}{
\begin{tabular}{ll | cccc}
\toprule
\multirow{3.5}{*}{\textbf{Dimension}} & \multirow{3.5}{*}{\textbf{Benchmark}} & \multicolumn{4}{c}{\textbf{Qwen3-VL-4B}} \\
\cmidrule(lr){3-6}
& & \textbf{Base} & \textbf{Flat-RL} & \textbf{\makecell{ComposeRL\\w/o Inter. Sup.}} & \textbf{ComposeRL} \\
\midrule
\multirow{4}{*}{STEM} 
& MMMU-Pro\textsubscript{avg}   & 51.20$^\dagger$ & 48.77 & 50.60 & \textbf{51.83} \\
& MathVista\textsubscript{mini}         & 56.90$^\dagger$ & 77.40 & 75.70 & \textbf{78.10} \\
& MathVision\textsubscript{TEST}        & 33.78$^\dagger$ & 39.57 & 43.62 & \textbf{46.25} \\
& MathVerse\textsubscript{mini}         & 45.61$^\dagger$ & 50.99 & 54.42 & \textbf{56.89} \\
\midrule
\multirow{2}{*}{\makecell[l]{General\\VQA}} 
& RealWorldQA            & 68.24$^\dagger$ & \textbf{68.76} & 68.63 & 67.82 \\
& MMStar                 & 58.93$^\dagger$ & 64.60 & 65.60 & \textbf{66.74} \\
\midrule
\multirow{3}{*}{\makecell[l]{Chart / Doc\\Understanding}} 
& DocVQA\textsubscript{VAL}             & 65.04$^\dagger$ & \textbf{85.29} & 83.61 & 84.28 \\
& ChartQAPro            & 31.45 & 31.07 & 31.06 & \textbf{32.50} \\
& Charxiv\textsubscript{(RQ)}           & 33.10$^\dagger$ & 37.80 & 39.40 & \textbf{41.24} \\
\midrule
\multirow{1}{*}{Grounding} 
& CountBenchQA             & 82.89$^\dagger$ & 82.69 & 84.73 & \textbf{85.64} \\
\midrule
\multicolumn{2}{l|}{\textbf{Average}} & 52.71 & 58.69 & 59.74 & \textbf{61.13} \\
\bottomrule
\end{tabular}
}
\end{table}

\noindent
\textbf{Out-of-Domain Generalization.}
To verify that ComposeRL improves general visual reasoning rather than overfitting to synthetic data, we evaluate models across ten multimodal out-of-domain benchmarks in \cref{tab:ood_evaluation_2b,tab:ood_evaluation_4b}. On \texttt{Qwen3-VL-4B}, ComposeRL achieves an average score of 61.13\%, outperforming both Flat-RL and the base model. This advantage holds consistently on the 2B scale and across capability dimensions, indicating that ComposeRL enhances generalizable reasoning rather than overfitting to synthetic data. Notably, while ComposeRL maintains competitive performance on document understanding and real-world VQA benchmarks, its gains are most pronounced on reasoning-intensive benchmarks such as MathVision, MathVerse, and Charxiv. We hypothesize that these improvements stem from structured cross-capability coordination during training: requiring the policy to ground visual evidence, extract symbolic quantities, and propagate them into downstream conditions, which acts as an implicit regularizer against narrow task-format overfitting, thereby transferring more effectively to complex unseen benchmarks.


\subsection{Ablation Study}
\label{sec:ablation_study}
\textbf{Ablation on $\lambda_{\text{mid}}$.}
To investigate how the strength of intermediate supervision impacts compositional learning, we vary $\lambda_{\text{mid}}$ while keeping all other hyper-parameters fixed, and evaluate the models across all depth tests. \cref{tab:ablation_lambda} shows the result. 
Increasing $\lambda_{\text{mid}}$ from $0.1$ to $0.25$ yields consistent improvements across all settings. 
Moreover, the performance gain grows monotonically with reasoning depth, confirming that intermediate supervision becomes critical as dependency chains lengthen. 
Further increasing $\lambda_{\mathrm{mid}}$ to $0.5$ reduces accuracy at all evaluated depths. This decline may reflect reduced emphasis on final-answer correctness as more reward weight is assigned to intermediate answers.
Therefore, we choose $\lambda_\text{mid}=0.25$ in our main result, which provides sufficient reward assignment without compromising end-to-end variable propagation.

\begin{table}[htbp]
    \centering
    \caption{Performance comparison of different values of $\lambda_\text{mid}.$ We report average accuracy using \texttt{Qwen3-VL-2B-Instruct} trained by ComposeRL.}
    \label{tab:ablation_lambda}
    \small
    \begin{tabular}{@{}lcccc@{}}
        \toprule
        $\lambda_\text{mid}$ & Depth-1 (avg.) & Depth-2 & Depth-3 & Depth-4 \\
        \midrule
        0.1  & 59.18\%          & 47.67\%         & 39.56\%  & 32.42\%         \\
        0.25 & {60.32\%} & {48.96\%} & {41.23\%}  & {35.44\%} \\
        0.5  & 58.54\%         & 46.93\%          & 39.01\%  & 31.30\%        \\
        \bottomrule
    \end{tabular}
\end{table}

\noindent
\textbf{Ablation on computation cost.} 
In our main experiments, ComposeRL achieves substantial improvements over the Flat-RL under a matched expected output-token budget. 
To account for potential discrepancies in input compute and data exposure, we profile the training statistics of \texttt{Qwen3-VL-2B} in \cref{tab:compute_cost}. 
The wall-clock training time increases by approximately $1.49\times$ and total input tokens nearly double. 
This input-token expansion stems directly from our compositional task formulation: each sample concatenates two distinct visual contexts and questions into a single query, thereby exposing the policy to twice as many atomic tasks per optimization step. 
To decouple the benefit of explicit cross-capability dependencies from increased input-token consumption and doubled atomic sample exposure, we further train an exposure-matched baseline, Flat-RL (2$\times$  steps), by doubling the training steps of Flat-RL.
As reported in \cref{tab:ablation_training}, scaling Flat-RL to $2\times$ steps yields only marginal gains: Depth-1 (avg.) improves by $+1.23\%$, Depth-2 increases by $+1.06\%$, and Depth-3 barely moves by $+0.46\%$. 
In contrast, ComposeRL outperforms Flat-RL ($2\times$ steps) on all compositional tests, while matching its single-capability accuracy. 
The results show that, under the evaluated budgets, doubling Flat-RL’s training steps does not close the compositional accuracy gap.


\begin{table}[htbp]
\centering
\small
\caption{Input token counts and wall-clock time for training \texttt{Qwen3-VL-2B} over 352 optimization steps under a matched expected output-token budget.}
\label{tab:compute_cost}
\begin{tabular}{lccc}
\toprule
Metric & Flat-RL & ComposeRL & Ratio \\
\midrule
Input tokens & $1.05\text{B}$ & $2.00\text{B}$ & $1.90\times$ \\
Wall-clock time & $39.50\text{ h}$ & $58.81\text{ h}$ & $1.49\times$ \\
\bottomrule
\end{tabular}
\end{table}

\noindent
\textbf{The necessity of data curation.}
To verify that the gains in compositional reasoning come from explicit data curation rather than simply adapting to a two-image input-output format, we train a Concat-RL baseline that directly concatenates the same paired images and questions under the identical setup, but without any dependency linking the two tasks. As shown in \cref{tab:ablation_training}, Concat-RL performs poorly across all settings, even worse than Flat-RL training on the original dataset. Without an explicit causal bridge, simply packing two unrelated tasks into one prompt introduces cross-image interference rather than compositional reasoning. These results confirm that our data curation is essential for unlocking compositional visual reasoning.

\begin{table}[htbp]
    \centering
    \caption{Ablation on training budget and data curation.}
    \label{tab:ablation_training}
    \small
    \resizebox{\columnwidth}{!}{ %
    \begin{tabular}{@{}lcccc@{}}
        \toprule
        Method & Depth-1 (avg.) & Depth-2 & Depth-3 & Depth-4\\
        \midrule
        Flat-RL & 59.79\% & 30.40\% & 23.65\% & 16.37\% \\
        Flat-RL ($2\times$ steps) & 61.02\% & 31.46\% & 24.11\% & 15.89\%\\
        Concat-RL & 52.38\% & 17.50\% & 8.29\% & 6.66\%\\
        \midrule
        ComposeRL & 60.32\% & 48.96\% & 41.23\% & 35.44\%\\
        \bottomrule
    \end{tabular}%
    }
\end{table}

\section{Analysis}
\label{sec:analysis}

\subsection{Why ComposeRL is Effective}
We attribute the effectiveness of ComposeRL to two complementary factors: structured multi-step reasoning induced by dependency-based data construction, and optimization driven by intermediate supervision.

\noindent
\textbf{Structured Compositional Reasoning.}
Training on ComposeVQA encourages the model to decompose compositional queries into explicit, causally ordered stages rather than treating subtasks independently. Qualitatively (see Appendix~\ref{appendix:case_study}), ComposeRL follows a structured solve-and-bridge execution pattern: it resolves each sub-problem in sequence, explicitly evaluates the bridge constraint, and propagates the updated condition before attempting the next stage. In contrast, Flat-RL frequently violates causal dependencies. Models often answer downstream subtasks using default visual cues before computing the required intermediate parameters, or failing to propagate resolved values across steps. Quantitatively, as shown in \cref{fig:analysis} (a), across all depth-3 test rollouts, ComposeRL resolves both intermediate variables in $49.90\%$ of samples on \texttt{Qwen3-VL-2B} and $62.70\%$ on \texttt{Qwen3-VL-4B}, compared to $29.60\%$ and $35.80\%$ for Flat-RL, respectively.

\noindent
\textbf{Explicit Intermediate Process Supervision.}
While compositional tasks teach the model how to chain subtasks, intermediate answer supervision ensures reliable optimization across steps. \cref{fig:analysis} (b) and \cref{fig:analysis} (c) compare the training accuracy of $q_1$ and the compositional query $q_{\text{comp}}$ with and without intermediate supervision at each training step. Under terminal rewards, the accuracy of $q_1$ saturates around $75\%$, keeping the end-to-end $q_{\text{comp}}$ accuracy approaching $60\%$. In contrast, by incorporating direct reward supervision on $y_1$, ComposeRL improves $q_1$ accuracy past $80\%$, which in turn raises overall composite accuracy to $65\%$.

\begin{table}[htbp]
  \centering
  \caption{The comparison of $\text{pass}@8$ accuracy across compositional depths on ComposeVQA.}
  \label{tab:pass8_by_depth}
  \small
  \begin{adjustbox}{max width=\columnwidth}
    \begin{tabular}{@{}llccc@{}}
      \toprule
      \textbf{Model} & \textbf{Method} &
      \textbf{Depth-2} & \textbf{Depth-3} & \textbf{Depth-4} \\
      \midrule
      \multirow{2}{*}{Qwen3-VL-2B}
        & Flat-RL   & 56.82\% & 48.84\% & 30.60\% \\
        & ComposeRL & 71.72\% & 65.38\% & 57.30\% \\
      \midrule
      \multirow{2}{*}{Qwen3-VL-4B}
        & Flat-RL   & 60.44\% & 55.95\% & 48.20\% \\
        & ComposeRL & 74.76\% & 70.17\% & 64.16\% \\
      \bottomrule
    \end{tabular}
  \end{adjustbox}
\end{table}

\subsection{Test-Time Scaling}
\label{sec:test-time_scaling}
A central question in reinforcement learning for reasoning is whether policy optimization merely sharpens the output distribution around pre-existing solution paths or genuinely expands the model's reasoning capability boundary under larger inference budgets. To investigate this, we evaluate test-time scaling by sampling $k=8$ rollouts per query and reporting $\text{pass}@8$ accuracy across compositional depths.
As shown in \cref{tab:pass8_by_depth}, ComposeRL substantially outperforms Flat-RL across all compositional depths and both model scales under $\text{pass}@8$, gaining $+14.90\%$ to $+26.70\%$ on Qwen3-VL-2B and $+14.22\%$ to $+15.96\%$ on Qwen3-VL-4B.
We attribute this persistent gap at $\text{pass}@8$ to the structural properties of dependency-based compositional reasoning. Consequently, additional rollouts from Flat-RL largely explore unconditioned visual guesses rather than valid trajectories, limiting the gains from repeated sampling. In contrast, by coupling compositional training with intermediate supervision, ComposeRL preserves trajectory diversity without entropy collapse and consistently unlocks valid compositional paths across deeper reasoning horizons.

\section{Conclusion}
In this paper, we show that improving compositional reasoning in MLLMs requires training on tasks with explicit dependencies rather than simply scaling multi-task data. We introduce {ComposeVQA}, which constructs compositional tasks via parameter bridging, and {ComposeRL}, which reinforces intermediate reasoning steps using rule-based answer verification. Empirically, they substantially narrow the compositional accuracy gap. Moreover, models trained only on depth-2 tasks generalize to more complex tasks and improve out-of-distribution performance. This paradigm informs compositional benchmark design and offers a simple, scalable recipe for training models that generalize across reasoning depths. Future work includes extending this framework to open-ended reasoning with learned process rewards and scaling compositional tasks to video, 3D, and interactive environments.


\section*{LLM Usage Statement}
In this study, large language models were used to improve the readability and clarity
of text originally written by the authors, as well as to generate code and content for dataset construction. All AI-generated and AI-assisted outputs were thoroughly reviewed, verified, and approved by the authors. The authors take full responsibility for the content, originality, and accuracy of this manuscript.
{
    \small
    \bibliographystyle{ieeenat_fullname}
    \bibliography{main}
}

\appendix


\onecolumn
\setcounter{page}{1}
\renewcommand*{\thepage}{S\arabic{page}}

\begingroup
  \centering
  \Large
  \textbf{\thetitle}\\
  \vspace{0.7em}Supplementary Material\\
  \vspace{1.0em}
  \par
\endgroup

\section{Dataset Details}
\subsection{Statistics of Dataset}
\label{appendix:training_dataset}
In \cref{tab:dataset-sources} we provide detailed information about the dataset used to construct the ComposeVQA dataset, grouped by visual capability. The training set draws on 38,929 atomic questions, and the test sets together draw on 29,238.

\begin{table*}[htbp]
  \centering
  \footnotesize
  \setlength{\tabcolsep}{8pt}
  \caption{Sources of the atomic questions used in our training and test sets. Counts are deduplicated by source dataset and question ID. The test column pools the depth-2, depth-3, and depth-4 test sets before deduplication.}
  \label{tab:dataset-sources}
  \begin{tabular}{@{}llcc@{}}
    \toprule
    \textbf{Capability} & \textbf{Source Dataset} & \textbf{Training Questions} & \textbf{Test Questions} \\
    \midrule
    \textbf{Chart \& OCR} & ArxivQA~\cite{li2024arxivqa} & 913 & 848 \\
      & ChartQA~\cite{masry-etal-2022-chartqa} & 2,544 & 1,190 \\
      & CoSyn-400K (Chart)~\cite{yang2025cosyn} & 903 & 1,311 \\
      & CoSyn-400K (Diagram)~\cite{yang2025cosyn} & 136 & 476 \\
      & CoSyn-400K (Table)~\cite{yang2025cosyn} & 817 & 1,302 \\
      & ECD-VQA~\cite{yang2025ecdvqa} & 810 & 1,054 \\
      & EvoChart~\cite{huang2025evochart} & 914 & 1,033 \\
      & InfographicVQA~\cite{mathew2022infographicvqa} & 877 & 1,242 \\
      & ReachQA~\cite{he2025reachqa} & 624 & 1,205 \\
    \midrule
    \textbf{Grounding, Counting \& Search} & GroundUI~\cite{zheng2025agentstudio} & 357 & 62 \\
      & MultiHop~\cite{li2026zebracot} & 2,429 & 476 \\
      & OOD-VQA~\cite{shi2024oodvqa} & 539 & 1,114 \\
      & OS-ATLAS~\cite{wu2025osatlas} & 82 & 30 \\
      & Pixel Reasoner~\cite{su2025pixelreasoner} & 315 & 84 \\
      & PixMo~\cite{deitke2025pixmo} & 1,322 & 1,112 \\
      & RefCOCOg~\cite{mao2016refcocog} & 135 & 15 \\
      & TallyQA~\cite{acharya2019tallyqa} & 1,374 & 1,114 \\
      & Visual Probe~\cite{lai2026minio3} & 83 & 48 \\
    \midrule
    \textbf{Knowledge \& Recognition} & A-OKVQA~\cite{schwenk2022aokvqa} & 29 & 126 \\
      & GQA~\cite{hudson2019gqa} & 857 & 436 \\
      & IconQA~\cite{lu2021iconqa} & 2,131 & 400 \\
      & KVQA~\cite{shah2019kvqa} & 36 & 224 \\
      & PopVQA~\cite{haklay2025popvqa} & 77 & 275 \\
      & VCR~\cite{zellers2019vcr} & 1,947 & 436 \\
      & ViQuAE~\cite{lerner2022viquae} & 23 & 104 \\
      & Visual7W~\cite{zhu2016visual7w} & 2,001 & 424 \\
      & VizWiz~\cite{gurari2018vizwiz} & 10 & 77 \\
      & VQAv2~\cite{goyal2017vqav2} & 255 & 394 \\
    \midrule
    \textbf{Spatial \& Action} & GameQA~\cite{tong2026gamerl} & 3,817 & 812 \\
      & Robo2VLM~\cite{chen2025robo2vlm} & 440 & 972 \\
      & Spatial-SSRL~\cite{liu2026spatialssrl} & 2,011 & 972 \\
      & STVQA-7K~\cite{batra2025stvqa} & 1,270 & 972 \\
    \midrule
    \textbf{STEM} & AI2D~\cite{kembhavi2016ai2d} & 39 & 215 \\
      & CoSyn-400K (Math)~\cite{yang2025cosyn} & 0 & 11 \\
      & Geo170K~\cite{gao2025gllava} & 2,886 & 1,210 \\
      & GeomVerse~\cite{kazemi2023geomverse} & 1,545 & 1,310 \\
      & GeoQA+~\cite{cao2022geoqa} & 954 & 1,351 \\
      & MMK12~\cite{meng2025mmeureka} & 899 & 1,389 \\
      & PathVQA~\cite{he2020pathvqa} & 1 & 186 \\
      & RAVEN~\cite{zhang2019raven} & 122 & 259 \\
      & TQA~\cite{kembhavi2017tqa} & 205 & 273 \\
      & VisualWebInstruct~\cite{jia2025visualwebinstruct} & 1,776 & 970 \\
      & VQA-RAD~\cite{lau2018vqarad} & 2 & 111 \\
      & We-Math 2.0 (Pro)~\cite{qiao2026wemath2} & 207 & 889 \\
      & We-Math 2.0 (Standard)~\cite{qiao2026wemath2} & 215 & 724 \\
    \midrule
    \textbf{Total} & & \textbf{38,929} & \textbf{29,238} \\
    \bottomrule
  \end{tabular}
\end{table*}

\vspace{0.8em}
\subsection{Question Filtering}
\label{appendix:question_filtering}
First, we use a rule-based filtering method to obtain $q_1$ candidates by reward type and retain $q_2$ candidates that contain digits in the question text and satisfy domain- and source-specific rules. After rule-based prefiltering, we use Qwen3.8-27B to screen source questions for each role in a compositional problem.

\noindent\textbf{Precursor question ($q_1$).}
The model receives the question text with its image and its annotated answer. It proposes a finite real value derived from the annotation and a definition that lets the solver recover the value from the original question and images without revealing the result. The definition specifies units, scale, and rounding where applicable.

\noindent\textbf{Successor question ($q_2$).}
The model receives the question text, its images, and a catalog of numerical spans enumerated from the text, with the answer withheld. It selects an instance whose value affects the answer and cannot be uniquely recovered from the remaining text and images. It also proposes a distinct, valid value for which the task remains well-defined. The model returns \texttt{skipped} when it finds no suitable candidate.

\begingroup
\tcbset{
  question filtering prompt/.style={
    enhanced jigsaw,
    breakable,
    width=\linewidth,
    title={#1},
    title after break={#1 (continued)},
    colback=white,
    colframe=black!65,
    colbacktitle=black!65,
    coltitle=white,
    fonttitle=\small\bfseries,
    fontupper=\normalfont\small,
    boxrule=0.5pt,
    arc=1mm,
    boxsep=0pt,
    left=0.8em, right=0.8em,
    top=0.6em, bottom=0.6em,
    toptitle=0.4em, bottomtitle=0.4em,
    before skip=0.6\baselineskip,
    after skip=0.6\baselineskip,
    before upper={\raggedright\setlength{\parindent}{0pt}\setlength{\parskip}{0.45em}}
  }
}
\DefineVerbatimEnvironment{QuestionFilteringJSON}{Verbatim}{
  fontsize=\footnotesize,
  breaklines=true,
  breaksymbolleft={},
  breakautoindent=false,
  breakindent=1em,
  listparameters={\setlength{\topsep}{0.2\baselineskip}}
}

\begin{tcolorbox}[question filtering prompt={Simplified filtering prompt for $q_1$}]
Given the question text and its annotated answer, derive one finite real value by using the answer directly or applying a deterministic conversion.
Write the value as a numerical string. Begin the definition with \texttt{Define new\_variable1 as}. It must identify a single quantity that requires solving the source question with its images where needed, without revealing the result. Specify units, scale, or rounding as needed.

\textbf{Output.} Return only JSON with the fields below. Use \texttt{needs\_images} to indicate whether solving requires the images.
If no candidate qualifies, return \texttt{skipped} with a short reason, the variable name, and the boolean image flag. Set the other fields to \texttt{null}.
\begin{QuestionFilteringJSON}
{"status": "ok", "new_variable": "new_variable1", "value": "7",
  "definition": "Define new_variable1 as ...", "method": "scalar",
  "precision_policy": "exact", "decimal_places": null, "unit": null,
  "scale": null, "needs_images": false, "reason": null}
\end{QuestionFilteringJSON}
\end{tcolorbox}

\begin{tcolorbox}[question filtering prompt={Simplified filtering prompt for $q_2$}]
Given the question, its images, and \texttt{numeric\_candidates}, select one
numerical span by its catalog ID. The input must affect the answer, and its value must be underdetermined by the remaining text and images. Propose a different, valid value as a numerical string that keeps the task well-defined. The bridge variable replaces only the selected occurrence.

\textbf{Output.} Return only JSON with the fields below. If no span qualifies,
return \texttt{skipped}, set the three selection fields to \texttt{null}, and
give a short reason.
\begin{QuestionFilteringJSON}
{"status": "ok", "candidate_id": 0, "semantic_role": "quantity",
  "counterfactual_value": "4", "reason": null}
\end{QuestionFilteringJSON}
\end{tcolorbox}

\vspace{0.6em}
\subsection{Compositional Question Verification}
\label{app:compositional_verification}

After question filtering, we pair verified source questions $q_1$ and $q_2$ from
different capability categories and source datasets, requiring distinct
images. Block A contains $q_1$ and the definition of its intermediate value
$y_1$. Block B contains $q_2$ with the selected numerical occurrence replaced by $\tilde{c}$. Each block retains its source image. Between the blocks, we insert the bridge $\tilde{c} = y_1 + \Delta$, where $\Delta = c - y_1^\star$ is the difference between the original $q_2$ parameter $c$ and the reference value $y_1^\star$ of $q_1$.
For each compositional sample, the program checks that substituting $y_1^\star$ into
the bridge recovers $c$ exactly. It also verifies the integrity of the
composed text and images and confirms that the final answer and reward settings match those of $q_2$.

We then give the model the compositional question, its images, the image bindings, and the bridge symbols, with the expected answer and intermediate value withheld. The model assesses the structure and dependency between the two blocks. We export a candidate only when all five audit flags are \texttt{true}.

\begin{tcolorbox}[question filtering prompt={Simplified verification prompt for $q_{comp}$}]
Use \texttt{content}, the images, \texttt{image\_bindings}, and
\texttt{bridge\_symbols} to assess the structure and dependency of the
composed question without solving either block.

\begin{itemize}
  \setlength{\itemsep}{0.15em}
  \setlength{\parsep}{0pt}
  \item Check that each image belongs to the correct block. The binding
  indices are zero-based and follow the order of image placeholders.
  \item Check that local variables have clear scopes and distinct names
  from the shared bridge symbols.
  \item Flag any explicit disclosure of the intermediate value or an
  answer-derived worked step. Allow the bridge offset and original givens,
  including givens that happen to equal the intermediate value.
  \item Check that solving Block B depends on Block A through the bridge.
  Flag a bypass when the visible text and images uniquely determine the
  missing input without solving Block A.
  \item Check that the final instruction clearly asks for Block B's answer alone.
\end{itemize}

\textbf{Output.} Return only JSON with the fields below. Set a flag to
\texttt{false} only for a concrete structural or semantic defect. Use
\texttt{reason} to explain your judgment and record any remaining uncertainty.
\begin{QuestionFilteringJSON}
{"images_bound_correctly": true, "variables_unambiguous": true,
  "no_result_leak": true, "genuine_dependency": true,
  "final_task_clear": true, "reason": "Short concrete audit summary."}
\end{QuestionFilteringJSON}
\end{tcolorbox}
\endgroup

\subsection{Example of Dataset}
We provide an example of our training set in this section. This example pairs a Tetris planning problem with a geometry problem. The maximum number of rows that the active tetromino can clear in Block~A gives the intermediate value $y_1$. The bridge maps $y_1$ to the side length $AC$ used to compute $\tan\angle DBC$ in Block~B. 

\begin{tcolorbox}[
  enhanced jigsaw,
  width=\linewidth,
  title={Example of Training Data},
  colback=white,
  colframe=black!65,
  colbacktitle=black!65,
  coltitle=white,
  fonttitle=\small\bfseries,
  fontupper=\normalfont\small,
  boxrule=0.5pt,
  arc=1mm,
  boxsep=0pt,
  left=0.8em, right=0.8em,
  top=0.6em, bottom=0.6em,
  toptitle=0.4em, bottomtitle=0.4em,
  before upper={\raggedright\setlength{\parindent}{0pt}\setlength{\parskip}{0.45em}}
]
Solve the following connected task. Variables inside each source block are
local to that block; only \(y_1\) and \(\tilde{c}\) are shared bridge
variables. Images belong to the block in which they appear.
Work out Block A as an intermediate task. The final response must answer
ONLY Block B, using the answer format requested in Block B.

\begingroup
  \setlength{\parskip}{0pt}
  \textbf{\texttt{[BEGIN BLOCK A]}}\par\smallskip
  \textbf{Rules:}\par
  1. The image shows a standard Tetris grid with 12 rows and 12 columns.\par
  2. The number and categories of actions done to the falling tetromino
  are not restricted, which means you can perform unlimited rotations
  and translations (moving left, right, or down) to position the tetromino
  as needed.\par
  3. Only consider rows cleared in this turn.\par
  4. There may not be an active tetromino (colored in red) falling in the image.
  \par
\endgroup
\smallskip

\noindent
\begin{minipage}[b]{0.63\linewidth}
  \raggedright
  \textbf{Question:}\par
  What's the maximum number of rows that can be cleared after positioning the
  active Tetrimino in this turn?\par
  Define \(y_1\) as the maximum number of rows that can be cleared in the
  current turn by positioning the active red tetromino shown in the
  accompanying image, considering only rows completed during this specific
  move.\par\smallskip
  \textbf{\texttt{[END BLOCK A]}}\par\vspace{0pt}
\end{minipage}\hfill
\begin{minipage}[b]{0.34\linewidth}
  \centering
  \includegraphics[trim=12bp 31bp 31bp 16bp,clip,
    width=\linewidth,height=0.15\textheight,keepaspectratio]
    {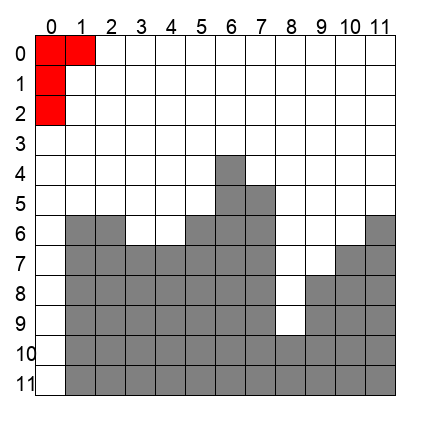}\par\vspace{0pt}
\end{minipage}\par

\textbf{Bridge constraint:}
\(\tilde{c} = y_1 + 3\).

\noindent
\begin{minipage}[b]{0.63\linewidth}
  \raggedright
  \textbf{\texttt{[BEGIN BLOCK B]}}\par\smallskip
  As shown in the figure, in \(\triangle ABC\), \(\angle C=90^\circ\),
  \(AC=\tilde{c}\), \(BC=2\). The perpendicular bisector of side \(AB\)
  intersects side \(AC\) at point \(D\) and side \(AB\) at point \(E\).
  Connecting \(DB\), what is the value of \(\tan \angle DBC\)?
  \par\smallskip
  \textbf{\texttt{[END BLOCK B]}}\par\vspace{0pt}
\end{minipage}\hfill
\begin{minipage}[b]{0.34\linewidth}
  \centering
  \includegraphics[trim=17bp 21bp 22bp 9bp,clip,
    width=\linewidth,height=0.10\textheight,keepaspectratio]
    {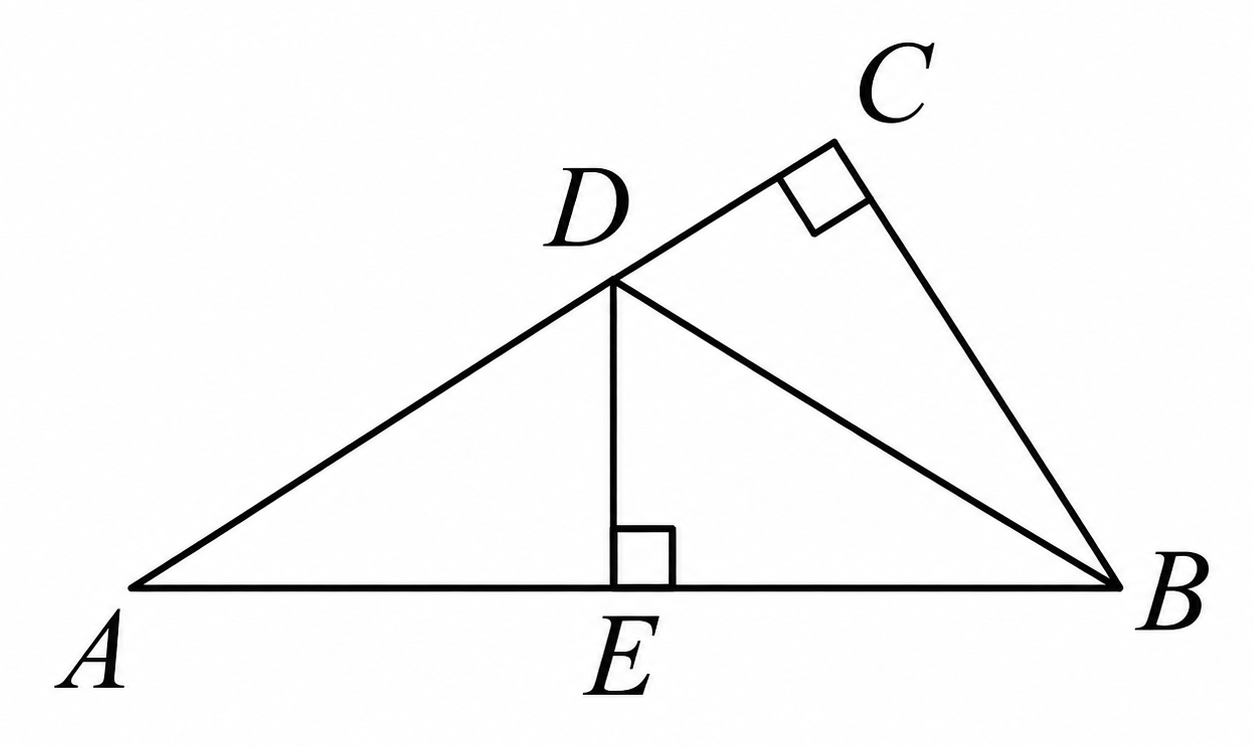}\par\vspace{0pt}
\end{minipage}\par

Return only the answer requested by Block B. Do not return Block A's answer
as the final answer.
\end{tcolorbox}

\newpage
\section{Experimental Details}

\Needspace{7\baselineskip}
\subsection{Training Prompt Template}
\label{appendix:training_prompt}

For reproducibility, we include the exact prompt format used during training (see \cref{fig:system_prompt}). The model was trained to first generate intermediate reasoning enclosed in \verb|<think>|...\verb|</think>|, including the original $q_1$ answer in a single \verb|<q1_answer>|...\verb|</q1_answer>| block before applying the bridge, and then provide the final answer to $q_2$ enclosed in \verb|<answer>|...\verb|</answer>|, using a single \verb|\boxed{...}| for concise, definitive results.

\begin{trainingpromptbox}

You are a helpful assistant tasked with answering a two-stage question about two images presented in order: Image A for Block A (q1), then Image B for Block B (q2). Begin your response directly with \verb|<think>|, and your response must include two parts:

\begin{promptsteps}
  \item \textbf{Reasoning}: A detailed, free-flowing chain of thought enclosed in \verb|<think>| and \verb|</think>| tags.
  \item \textbf{Final Answer}: A clear, conversational response enclosed in \verb|<answer>| and \verb|</answer>| tags, using \verb|\boxed{}| notation when the question has a definitive answer.
\end{promptsteps}

\PromptHeading{Reasoning Instructions}

\begin{promptitems}
  \item The reasoning section must be inside \verb|<think>| \ldots\ \verb|</think>| tags.

  \item Solve Block A (q1) using Image A first. Use its answer as an intermediate result to obtain the actual Block B (q2) question, then solve q2 using Image B.

  \item After solving Block A and before using its result for Block B, output exactly one \verb|<q1_answer>...</q1_answer>| block inside \verb|<think>...</think>|. Include only q1's original answer in its requested format (for example, a choice label, number, or coordinate string), without explanation or \verb|\boxed{}|.

  \item The \verb|<q1_answer>| content must be the answer to the original Block A question, before any bridge encoding or calculation. Keep this block inside the reasoning section; the final \verb|<answer>| section must still answer only q2.

  \item The reasoning should resemble a stream of consciousness: explore, test hypotheses, backtrack if necessary, reflect, and refine.


  \item Use reasoning strategies such as:
    \begin{promptitems}
      \item \textbf{Planning} -- outline possible approaches before committing.
      \item \textbf{Exploration} -- consider multiple image regions or interpretations, even unlikely ones.
      \item \textbf{Evaluation} -- compare alternatives and verify against visual evidence.
      \item \textbf{Reflection} -- revisit earlier ideas if they may still be viable.
    \end{promptitems}

  \item Thoroughly examine and cross-check relevant image regions before narrowing down.

  \item If the image is ambiguous, make a reasonable inference based on visual and contextual cues.

  \item End the reasoning once you are confident in the conclusion.
\end{promptitems}

\PromptHeading{Final Answer Instructions}

\begin{promptitems}
  \item The answer section must be enclosed in \verb|<answer>| \ldots\ \verb|</answer>| tags.

  \item The \verb|<answer>| section should stand on its own as a response to Block B (q2): it must provide necessary context and justification for the q2 conclusion without reading \verb|<think>|. Do not include the q1 answer or bridge calculations in \verb|<answer>|.
    \begin{promptitems}
      \item Do NOT refer to the \verb|<think>| section (avoid phrases like ``as explained above'' or ``from the reasoning'').
    \end{promptitems}

  \item Boxed result:
    \begin{promptitems}
      \item If Block B requests a JSON array of boxes or points for grounding or clicking, output only that array inside \verb|<answer>|, without prose or \verb|\boxed{}|; this overrides the boxed rule and format example below.

      \item If the q2 question has a definitive, concise answer (a number, word, phrase, or label), include a conversational, natural response followed by exactly one boxed result using LaTeX: \verb|\boxed{final_result}|.

    \end{promptitems}
\end{promptitems}

\par\noindent
\begin{minipage}{\linewidth}

\PromptHeading{Format Example}

\begin{lstlisting}[style=trainingpromptcode]
<think>
Detailed reasoning goes here...
<q1_answer>Original answer to Block A goes here...</q1_answer>
Continue reasoning about the bridge and Block B...
</think>
<answer>
Self-contained response to Block B (q2) goes here...
Following the response, if a concise final result exists, include: \boxed{final_result}. If no concise result, respond naturally without \boxed{}.
</answer>
\end{lstlisting}

\end{minipage}\par
\end{trainingpromptbox}

\begingroup
  \captionof{figure}{System prompt used during training.}
  \label{fig:system_prompt}
\endgroup

\subsection{Training Dynamics}

\begin{figure}[htbp]
    \centering
    \includegraphics[width=0.95\textwidth]{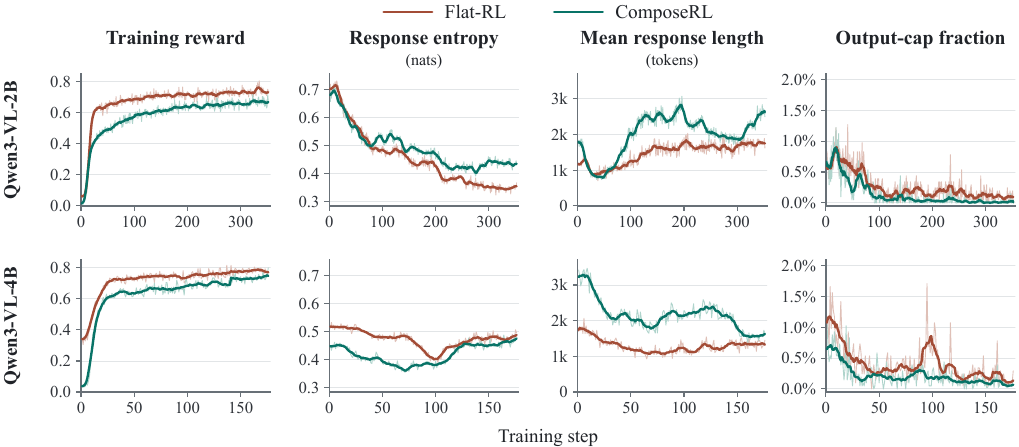}
    \caption{Training dynamics of ComposeRL and Flat-RL on \texttt{Qwen3-VL-2B} (top, 352 steps) and \texttt{Qwen3-VL-4B} (bottom, 176 steps). From left to right, we track training reward, response entropy, mean response length, and the fraction of rollouts reaching the 8,192-token output cap. Faint curves show raw step-level values, and solid curves denote smoothed moving averages.}
    \label{fig:training_dynamics}
\end{figure}

\cref{fig:training_dynamics} compares the training dynamics of ComposeRL and Flat-RL on \texttt{Qwen3-VL-2B} and \texttt{Qwen3-VL-4B}. On training reward, Flat-RL starts higher, because the base checkpoint already performs reasonably well on atomic tasks but struggles on depth-2 compositional queries. Despite the harder objective, ComposeRL improves rapidly during the 40-step warm-up and continues climbing steadily once intermediate answer supervision is enabled at step 40, without reward spikes or training instability.

Across policy entropy, response length, and truncation rate, ComposeRL exhibits healthy optimization behavior. Overall, response entropy stays smoothly bounded around 0.4--0.5 nats across both model scales, indicating steady exploration without premature policy collapse or divergence. In terms of average response length, despite solving a harder compositional task in each rollout, ComposeRL exhibits no substantial increase in mean response length compared to Flat-RL. This demonstrates that the marked improvements of ComposeRL in compositional reasoning stem from structured, concise step-by-step execution rather than merely generating longer reasoning traces.
Meanwhile, the fraction of rollouts hitting the 8,192-token completion limit drops rapidly to near zero ($<0.2\%$) on both models, confirming that the soft overlong penalty keeps reasoning traces concise and well-bounded.


\subsection{Task-Specific Verifier Details}
\label{appendix:verifier_details}

To obtain fine-grained reward signals during RL optimization and accurate evaluation results during inference, we adopt the task-specific verification framework introduced in Vero~\cite{sarch2026vero}. 
It dispatches each task prediction to a verifier tailored to its native answer modality and annotation structure. 
Because all atomic subtasks in ComposeVQA are curated to admit objectively verifiable targets, we can use these rule-based verifiers for more accurate training signal.

\noindent
\textbf{Routing and Answer Extraction.}
Each atomic instance $(I_j, q_j, y_j^*)$ in a compositional chain retains its source dataset identity and verifier routing tag. For a generated rollout, our parser first extracts the intermediate prediction $y_1$ enclosed within \texttt{<q1\_answer>...</q1\_answer>} and the terminal prediction $y_2$ enclosed within \texttt{<answer>...</answer>} (see Appendix~\ref{appendix:training_prompt}). Each extracted prediction is then evaluated against its ground-truth via $\text{Verifier}_{q_j}(y_j, y_j^*)$ in \cref{eq:answer_verification}.

\noindent
\textbf{Rule-Based Verifier.}
Across the five visual reasoning domains in ComposeVQA (see Appendix~\ref{appendix:training_dataset}), both intermediate and terminal predictions are scored by seven deterministic verifiers:
\begin{itemize}
    \item \textbf{Multiple Choice ($\in \{0, 1\}$):} Extracts a single canonical option letter and checks for exact match against the ground-truth.
    \item \textbf{Numeric \& Counting ($\in \{0, 1\}$):} Parses numerical and mathematical answers using symbolic normalization via \texttt{MATH-VERIFY}, and checks mathematical equivalence within a small numerical tolerance when applicable.
    \item \textbf{String Match ($\in \{0, 1\}$):} Verifies exact string equality against the ground-truth after normalization.
    \item \textbf{List String Match ($\in \{0, 1\}$):} Checks whether the prediction matches any valid reference entry in a ground-truth set.
    \item \textbf{Ordering ($\in [0, 1]$):} Evaluates ordered sequence predictions by assigning a full score of $1.0$ for an exact permutation match and a discounted partial score of $0.2$ when the predicted elements match the ground-truth set in an incorrect order.
    \item \textbf{Grounding ($\in [0, 1]$):} Parses predicted 2D bounding boxes normalized to $[0, 1000]$, computes optimal bipartite matching against ground-truth boxes via the Hungarian algorithm, and returns the F1 score at an $\text{IoU} \ge 0.5$ threshold.
    \item \textbf{Clicking / Pointing ($\in [0, 1]$):} Parses predicted 2D point coordinates in the normalized $[0, 1000]$ coordinate space and returns $1$ if the point falls within the ground-truth target bounding box, and $0$ otherwise.
\end{itemize}

\vspace{-0.2cm}
\subsection{Reward Formulation and Training Hyper-parameters}
\label{app:reward_hyperparams}

\textbf{Complete Scalar Reward and Overlong Penalty.}
Complementing \cref{eq:total_reward} in Sec.~\ref{sec:methodology}, the total scalar reward optimized by GSPO incorporates the soft overlong length penalty~\cite{yu2025dapo} to prevent degenerate rollouts:
\begin{equation}
    R_{\text{total}}(o_i) = R_i + R_{\text{overlong}}(o_i),
\end{equation}
where $R_i$ is the reward defined in \cref{eq:total_reward}. Following the setting of \citet{yu2025dapo}, the soft overlong penalty ramps linearly within a trailing buffer zone $[L_{\max} - B,\, L_{\max}]$:
\begin{equation}
    R_{\text{overlong}}(o_i) = \min\!\left(-\frac{|o_i| - (L_{\max} - B)}{B}\lambda_{\text{len}},\, 0\right),
\end{equation}
where $|o_i|$ denotes the generated response length in tokens, $L_{\max}$ is the maximum training completion budget, and the buffer size and penalty scale are set to $B = 2,048$ and $\lambda_{\text{len}} = 1.0$, respectively.

\noindent
\textbf{Training Hyper-parameters and Infrastructure.}
All RL runs are implemented using VeRL with FSDP2 distributed training and vLLM for rollout generation. Tab.~\ref{tab:train_hyperparams} summarizes the full set of optimization hyper-parameters.

\begin{table}[htbp]
\centering
\caption{RL training settings for ComposeRL and matched baselines.}
\label{tab:train_hyperparams}
\small
\setlength{\tabcolsep}{4pt}
\renewcommand{\arraystretch}{1.05}
\begin{tabularx}{\linewidth}{@{}l>{\raggedright\arraybackslash}X@{\hspace{1.5em}}l>{\raggedright\arraybackslash}X@{}}
\toprule
\textbf{Hyper-parameter} & \textbf{Value} & \textbf{Hyper-parameter} & \textbf{Value} \\
\midrule
RL algorithm & GSPO
  & Temperature / top-$p$ & 1.0 / 1.0 \\
Global batch size & 256
  & Max completion length ($L_{\max}$) & 8,192 tokens \\
PPO mini-batch size & 128
  & Overlong buffer ($B$) & 2,048 tokens \\
Group size ($G$) & 8
  & Length penalty scale ($\lambda_{\mathrm{len}}$) & 1.0 \\
Learning rate & $1\times10^{-6}$ (cosine decay)
  & Format weight ($\lambda_{\mathrm{fmt}}$) & 0.2 \\
LR warmup steps & 40
  & Intermediate weight ($\lambda_{\mathrm{mid}}$) & $0\rightarrow0.25$ \\
Gradient norm clip & 1.0
  & Training precision & fp16 \\
Clip threshold ($\epsilon$) & 0.0003
  & KL coefficient ($\beta$) & 0 \\
\bottomrule
\end{tabularx}
\end{table}

\newpage
\section{Case Study}
This section presents a qualitative case study to illustrate the different reasoning trajectories generated by ComposeRL and Flat-RL on an unseen depth-3 task. As shown in \cref{fig:depth3-trajectory}, ComposeRL executes the task in strict dependency order. In contrast, Flat-RL exhibits a causal order violation. 
This comparison illustrates how compositional training encourages a step-by-step solve-and-bridge pattern and helps avoid logical errors in multi-step tasks.
\label{appendix:case_study}
\begin{figure*}[!ht]
  \centering
  \DepthThreeTrajectory
  \caption{ComposeRL and Flat-RL reasoning trajectories on the same depth-3
    task.}
  \label{fig:depth3-trajectory}
\end{figure*}

\section{Extended Test-Time Scaling Analysis}
\label{app:passk_scaling}

\begin{figure}[htbp]
    \centering
    \includegraphics[width=\textwidth]{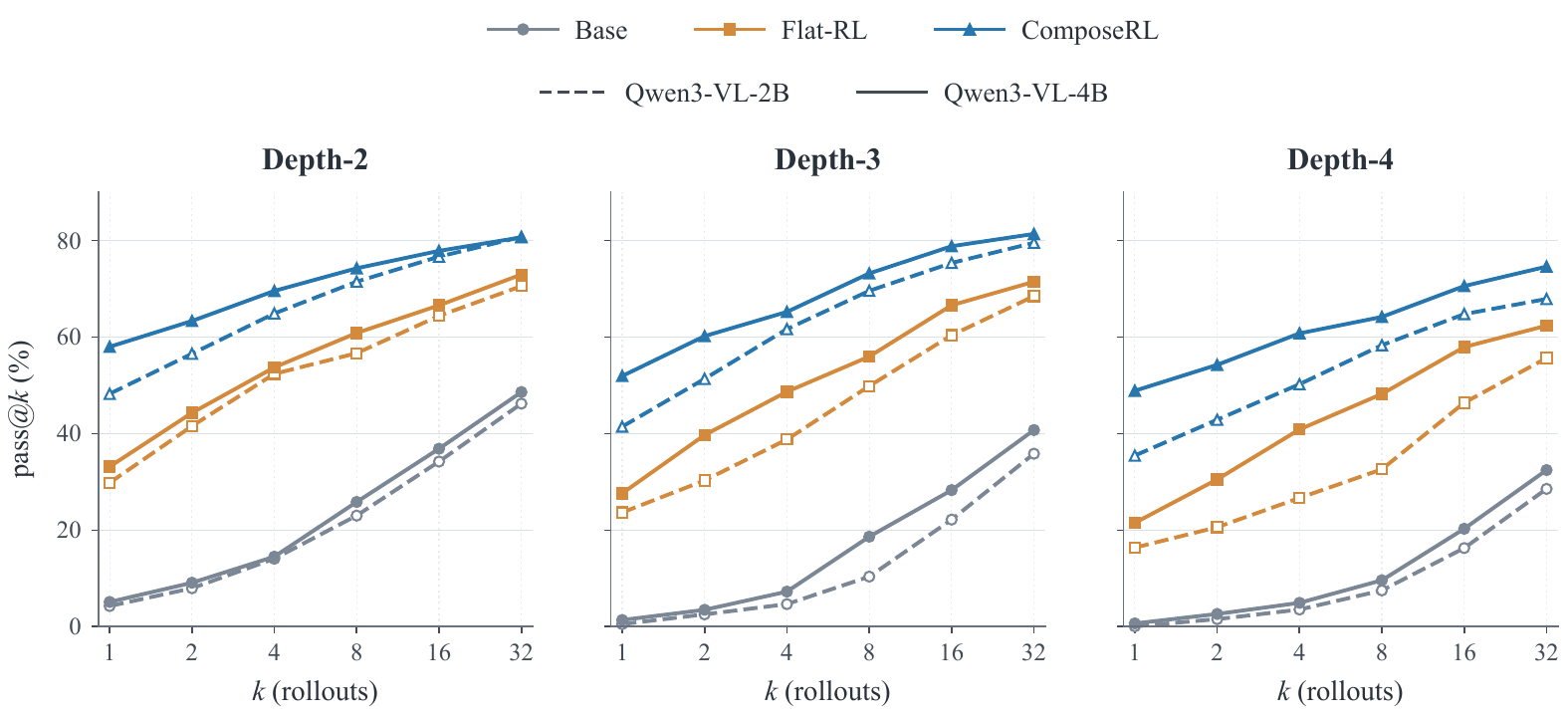}
    \caption{Test-time scaling across depth-2, depth-3, and depth-4 splits of ComposeVQA for Qwen3-VL-2B (dashed) and Qwen3-VL-4B (solid). ComposeRL consistently outperforms both Base and Flat-RL, achieving over $4$ times higher sampling efficiency than Flat-RL.}
    \label{fig:pass_at_k_by_depth}
\end{figure}

To further examine whether compositional reinforcement learning expands the reasoning capability boundary of the model rather than merely sharpening its output distribution around existing solution paths (see Sec.~\ref{sec:test-time_scaling}), we extend the test-time scaling evaluation in \cref{tab:pass8_by_depth} to larger sampling budgets up to $k=32$ and include the instruction-tuned base models alongside Flat-RL and ComposeRL. For each query across depth-2, depth-3, and depth-4 splits on ComposeVQA, we draw $n=32$ independent rollouts under identical decoding parameters and compute the unbiased $\text{pass@}k$ accuracy for $k \in \{1, 2, 4, 8, 16, 32\}$. The scaling trajectories for both Qwen3-VL-2B and Qwen3-VL-4B are shown in \cref{fig:pass_at_k_by_depth}.

\noindent
\textbf{Capability Boundary Expansion Over Base Models.}
Across sampling budgets up to $k=32$, ComposeRL shifts the entire $\text{pass@}k$ curve upward and maintains a wide margin over the base model across all depths and model scales. Because multi-step compositional queries require accurate visual grounding and exact variable propagation at every bridge, unguided sampling from the base model rarely finds valid end-to-end trajectories even with 32 attempts.

\noindent
\textbf{Sustained Advantage Over Flat-RL.}
Although Flat-RL also improves with larger $k$ and narrows the initial gap relative to $\text{pass@}1$, a clear margin persists through $k=32$, particularly on unseen depth-3 and depth-4 chains. Meanwhile, ComposeRL continues to gain from $k=8$ to $k=32$ without early saturation. Notably, Qwen3-VL-2B trained with ComposeRL outperforms the larger Qwen3-VL-4B trained with Flat-RL at every sampling budget across all three depths, indicating that explicit dependency training yields structural gains that neither larger model scale nor standard multi-task RL achieves alone.

\noindent
\textbf{Test-Time Compute Efficiency.}
Across all depths and both model scales, ComposeRL at $\text{pass@}8$ consistently surpasses Flat-RL at $\text{pass@}32$, reducing the sampling budget required for comparable accuracy by more than $4$ times. Moreover, the 2B ComposeRL model nearly matches the 4B variant at $k=32$ on the trained depth-2 split, and a persistent capacity gap remains on deeper compositional chains, suggesting that test-time sampling compensates for smaller model capacity within trained horizons but cannot fully replace scale on longer unseen chains.

\section{Limitation}
Our method operates within the RLVR paradigm, limiting its current applicability to tasks with objectively verifiable answers. Extending to open-ended reasoning or unstructured semantic dependencies would require learned process rewards. Furthermore, our evaluation is confined to static multi-image benchmarks spanning five VQA domains formulated as linear chains, whereas real-world reasoning often involves non-linear task graphs. How to relax these verification and structural constraints without sacrificing reward reliability remains an open question.

\end{document}